%% file: main.tex
\documentclass[11pt]{article}
\usepackage[margin=2.5cm]{geometry}
\usepackage{xurl}
\usepackage{fontspec}
\usepackage{polyglossia}
\setdefaultlanguage{english}
\setotherlanguage{arabic}
\newfontfamily\arabicfont[Script=Arabic, Scale=1.1, Path=fonts/,
  BoldFont=FreeSerifBold.ttf]{FreeSerif.ttf}
\newcommand{\ps}[1]{\textarabic{#1}}

\usepackage{amsmath}
\usepackage{booktabs}
\usepackage{graphicx}
\usepackage[authoryear,round]{natbib}
\title{Where Pashto ASR errors come from: read versus unscripted speech, variety, orthography and script}
\author{Hanif Rahman\thanks{Independent Researcher. Email: \texttt{hanif@hanifrahman.com}}}
\date{}

\begin{document}
\maketitle

\begin{abstract}
Published Pashto speech recognition results come from read speech or broadcast news, and a single word error rate (WER) mixes several error sources. We evaluate eleven systems (four multilingual models, seven Pashto fine-tunes) on FLEURS read speech and on 9.3~hours of unscripted Pashto from 31 speakers of three varieties in the Omnilingual ASR Corpus, unseen in training by all but OmniASR. Headline results exclude 46 clips whose transcripts the author's audit found not to record the speech; the main rankings hold with them kept. We separate errors by source, with speaker-level intervals and Holm-corrected tests. Read-speech rankings do not hold. SeamlessM4T is 8.7 to 9.0 points behind the best fine-tuned systems on FLEURS but 5.5 to 6.2 points ahead of them on unscripted speech, and a third-party Whisper fine-tune shows the same reversal. OmniASR, trained on this corpus, does not beat them on held-out speakers. For the strongest systems, 18 to 33\% of substitutions differ from the reference only in one of Pashto's five yeh letters. A blind, author-led native-speaker audit of 300 such substitutions finds 62\% are real errors on grammatical endings and 34\% lie in the references, whose spelling is non-standard far more often in Southern (39\%) than Central (5\%) transcripts. Variety explains at most 26\% of per-speaker WER variance. Whisper large-v3 scores near-perfect script fidelity yet writes almost no Pashto-specific letters, so a script check alone passes non-Pashto output. One runaway output adds 3.2 points to a system's WER. We release all hypotheses, annotations and code.
\end{abstract}

\input{sections/01_intro}
\input{sections/02_related}
\input{sections/03_background}
\input{sections/04_data}
\input{sections/05_systems}
\input{sections/06_scoring}
\input{sections/07_results}

\input{sections/08_discussion}
\input{sections/09_limitations}
\input{sections/10_conclusion}
\input{sections/backmatter}
\input{sections/appendix}

\bibliographystyle{plainnat}
\bibliography{references}

\end{document}

%% file: sections/01_intro.tex
\section{Introduction}
\label{sec:intro}

Pashto is spoken by tens of millions of people in Afghanistan and Pakistan, and several public speech recognition systems now claim to support it. To our knowledge, every published evaluation of those systems uses read speech or broadcast news: the FLEURS benchmark \citep{Conneau2022FLEURS}, Common Voice \citep{Ardila2020CommonVoice,Rahman2026PashtoCV}, or the licensed ELRA broadcast-news corpus \citep{Mostefa2012Pashto,Sehar2025Whisper}. Read benchmarks are known to overstate performance on unscripted speech in other languages \citep{Szymanski2020WER,Likhomanenko2021Rethinking}, and we know of no measurement of the gap for Pashto. A single WER figure also hides where the errors come from. In Pashto it mixes at least five sources: the speaking style, the speaker's variety, the spelling conventions of the reference transcripts, whether the output is Pashto at all, and occasional decoding failures. Each source needs a different fix, so a single figure gives someone building a better system little to act on.

The Pashto portion of the Omnilingual ASR Corpus \citep{OmniASR2025} makes the measurement possible. It contains unscripted answers to everyday questions from 31 speakers, labelled as Southern, Northern or Central Pashto, and none of the systems we evaluate except one was trained on it. We evaluate eleven systems on this material and on FLEURS: four multilingual models with Pashto support (SeamlessM4T-v2, MMS-1B, OmniASR and Whisper large-v3), five public Pashto fine-tuned models released by the author, and two public Pashto fine-tunes by others. We then ask five questions:

\begin{enumerate}
\item Do rankings on read speech hold on unscripted speech?
\item How much does WER differ between varieties, and is that difference larger than the difference between speakers of one variety?
\item How much of the error in Pashto's yeh letters is recognition error, and how much lies in the reference spellings?
\item Does script-level evaluation detect output in the wrong language?
\item How much can a few runaway decodes move a corpus WER figure?
\end{enumerate}

In brief, first, rankings do not hold. SeamlessM4T is 8.7 to 9.0 points behind the best fine-tuned systems on FLEURS (6.6 to 7.1 without references that contain numerals) and 5.5 to 6.2 points ahead of them on unscripted speech. A third-party Whisper large-v3 fine-tune shows the same reversal against the author's strongest model, and a system trained on the unscripted corpus itself does not beat either on held-out speakers. Between 31 and 43\% of SeamlessM4T's lead is yeh spelling; with spelling ignored it still leads both fine-tunes on unscripted speech, but only its lead over \texttt{w2v-b2-aug} remains significant. Second, for the strongest systems Southern Pashto scores 8 to 12 points worse than Central, and a quarter to a half of this gap comes from how the Southern recordings were transcribed. Speakers also matter more than varieties: variety explains only 10 to 26\% of the variance in per-speaker WER, although differences between speakers here also include differences in recording and transcription. Third, for the best systems 18 to 33\% of word substitutions differ from the reference only in one of Pashto's five yeh letters. A blind, author-led native-speaker audit of 300 of these finds that about three in five are real errors on grammatical endings and about one in three lie in the references. The yeh letters are therefore both a recognition problem and a data problem. Fourth, Whisper large-v3 produces Arabic-script output with near-perfect script fidelity but almost no Pashto-specific letters, so a script check alone passes output that is not Pashto. Fifth, a single runaway utterance adds 3.2 points to one system's FLEURS WER.

The paper makes five contributions:
\begin{itemize}
\item an evaluation of eleven ASR systems on 9.3~h of unscripted Pashto from 31 speakers in three varieties, alongside FLEURS, with every hypothesis released;
\item a scoring protocol with three normalisation levels, a repeat-capped WER, a Pashto-letter recall measure to accompany script fidelity, speaker-level confidence intervals and corrected significance tests, released as code;
\item a documented rule for detecting transcript mismatches in the Omnilingual Pashto data, with a single-listener audit of every flagged utterance, the list of flagged utterances and the audit labels;
\item a blind, author-led native-speaker audit of 300 yeh-letter substitutions, released with clip identifiers;
\item recommendations for Pashto ASR training and evaluation that follow from the measurements.
\end{itemize}

We train no new models and make no causal claims about training choices. The fine-tuned systems differ in architecture, training data and training length all at once, so differences between them describe the systems as released, not the effect of any one design decision. This paper builds on our earlier benchmark preprint \citep{Rahman2026Benchmark}, which evaluated most of these systems on FLEURS and Common Voice. Here we test them on unscripted speech that none of the fine-tuned systems saw in training, and we show that one of that preprint's claims, that data augmentation removed cross-domain degradation, is not supported (Section~\ref{sec:res-read}).

Section~\ref{sec:related} reviews related work and Section~\ref{sec:background} describes the Pashto script and orthography. Sections~\ref{sec:data} to~\ref{sec:scoring} describe the data, systems and scoring, Section~\ref{sec:results} reports results, and Sections~\ref{sec:discussion} to~\ref{sec:conclusion} discuss recommendations and limitations.

%% file: sections/02_related.tex
\section{Related work}
\label{sec:related}

\subsection{Evaluating ASR beyond read benchmarks}

\citet{Szymanski2020WER} compared commercial systems on a public benchmark and on real spontaneous conversations and found WER on the conversations far above the published benchmark figures. \citet{Likhomanenko2021Rethinking} found that acoustic models trained on one corpus often transfer poorly to others and argued that an average over many benchmarks is a better guide to real-world performance than any single one. Vistaar \citep{Bhogale2023Vistaar} applied the same idea to 12 Indian languages, assembling 59 benchmarks across languages and domains and evaluating public and commercial systems on all of them. \citet{Nakamura2008spontaneous} traced part of the gap between read and spontaneous speech to acoustic differences between the two speaking styles. For Urdu, which shares the Perso-Arabic script with Pashto and is spoken alongside it in Pakistan, \citet{Arif2025WERUrdu} built a conversational test set. They found SeamlessM4T best on read speech but Whisper-large best on conversational speech, a reversal of rankings. We know of no evaluation of this kind for Pashto: every published result we found is on read speech or broadcast news.

\subsection{Variety and speaker variation}

For Arabic, the MGB-2 challenge \citep{Ali2016MGB2} evaluated recognition of multi-dialect broadcast speech, and Casablanca \citep{Talafha2024Casablanca} released speech in eight Arabic dialects annotated with dialect, gender and code-switching. \citet{Feng2021survey} quantified how ASR error differs between groups of speakers. We know of no comparable measurement for Pashto. Common Voice Pashto has no reliable dialect labels \citep{Rahman2026PashtoCV,Jahani2026PashtoCV}, and FLEURS has none.

\subsection{Normalisation, orthography and the choice of metric}

WER depends on how references and hypotheses are normalised. \citet{Manohar2024Normalization} showed that Whisper's default text normaliser removes vowel signs from Indic scripts and lowers WER artificially. \citet{AdvocateCER2025} argued for character error rate in multilingual evaluation. \citet{Bandarupalli2025PeroArabic} addressed the processing of Perso-Arabic scripts for ASR, and \citet{Arif2025WERUrdu} benchmarked Urdu ASR systems, including Whisper, MMS and SeamlessM4T. Pashto adds a specific difficulty: five yeh letters that mark gender, number, case and person and that writers do not use consistently (Section~\ref{sec:background}). Our fine-tuning study \citep{Rahman2026Whisper} found word-final suffix confusion among the most frequent errors of fine-tuned Whisper models on Common Voice Pashto. We know of no earlier work that measures how much of Pashto WER sits in these letters.

\subsection{Script and language errors}

The documented Whisper training data include 63 hours of Pashto speech, all paired with English translations and none with Pashto transcripts \citep[Appendix~E]{Radford2023Whisper}; large-v3 was trained on further data that is not documented per language. On Pashto audio it produces Arabic, Persian or Urdu text \citep{Rahman2026Benchmark}, and \citet{Sehar2025Whisper} evaluated it on Pashto in zero- and few-shot settings. We proposed the script fidelity rate (SFR) to detect output in the wrong script without a reference transcript \citep{Rahman2026SFR}. SFR counts characters in the expected script, so it cannot separate Pashto from Persian or Urdu written in the same script. This paper adds a check for that case.

\subsection{Pashto ASR}

\citet{Mostefa2012Pashto} described an early corpus of Pashto broadcast speech. Open resources began with Common Voice Pashto \citep{Rahman2026PashtoCV,Jahani2026PashtoCV}, now one of the larger language collections in Common Voice. \citet{Sehar2025Whisper} evaluated Whisper on Pashto in zero- and few-shot settings. Our own earlier preprints compared strategies for fine-tuning Whisper on Common Voice Pashto \citep{Rahman2026Whisper}, benchmarked zero-shot and fine-tuned systems on FLEURS and Common Voice \citep{Rahman2026Benchmark}, and proposed a reference-free check for output in the wrong script \citep{Rahman2026SFR}. The present paper reuses five of the benchmark's fine-tuned models and reproduces its FLEURS results (Appendix~\ref{app:reproduction}), but its test data, analyses and audits are new. All of this work uses read speech or broadcast news; Sehar et al.\ used the ELRA broadcast-news corpus of \citet{Mostefa2012Pashto}. The Omnilingual ASR release \citep{OmniASR2025} added unscripted Pashto in three varieties as part of a 348-language corpus. It reports error rates averaged over all languages, including for MMS and XLS-R encoders fine-tuned on its data, but gives no results for Pashto and does not analyse sources of error.

To our knowledge, this paper is the first evaluation of Pashto ASR on unscripted, variety-labelled speech that the evaluated systems did not see in training. It is also the first to separate Pashto WER into speaking style, variety and speaker, orthography, output language and decoding failure, with speaker-level uncertainty.

%% file: sections/03_background.tex
\section{Pashto varieties, script and orthography}
\label{sec:background}

\subsection{Varieties}

ISO~639-3 assigns separate codes to Southern Pashto (\texttt{pbt}), Northern Pashto (\texttt{pbu}) and Central Pashto (\texttt{pst}), and the Omnilingual corpus labels its recordings with these codes. The varieties differ in pronunciation, most visibly in the sounds written with \ps{ښ} and \ps{ږ}, and in vocabulary \citep{Tegey1996grammar}. The corpus does not record where its speakers come from, so we use its labels as released and make no claim about which regional forms each label covers.

\subsection{Script}

Pashto is written in an extended Arabic script, the same script family as Persian and Urdu. It adds letters that those languages lack, among them the retroflex consonants \ps{ټ ډ ړ ڼ}, the fricatives \ps{ښ ږ}, the affricates \ps{ځ څ}, the Pashto gaf \ps{ګ} and the vowel letters \ps{ې ۍ} \citep{Tegey1996grammar,Shahedkhel2019}. Urdu writes its own retroflex consonants with different letters (\ps{ٹ ڈ ڑ}), so Pashto and Urdu text can be told apart by letter inventory even though both are Arabic script. Short vowels are normally left unwritten.

These facts matter for evaluation in two ways. A system that writes Persian or Urdu instead of Pashto still produces Arabic script, so a script-level check passes it; the presence of Pashto-specific letters is a better signal (Section~\ref{sec:metrics}). And Pashto, Persian, Urdu and Arabic letters that look alike often have different code points, so text must be normalised before WER means anything (Section~\ref{sec:norm}).

\subsection{The yeh letters}
\label{sec:yeh}

Standard Pashto distinguishes five letters derived from Arabic yeh \citep{Tegey1996grammar}. At the end of a word they mark grammatical categories: \ps{ی} the masculine singular ending \textit{-ay} (\ps{سړی} \textit{saṛay} `man'); \ps{ي} the ending \textit{-i}, as in the masculine plural (\ps{سړي} \textit{saṛi} `men'); \ps{ې} the ending \textit{-e}, as in many feminine plurals (\ps{ښځې} `women'); \ps{ۍ} the feminine ending \textit{-əy}; and \ps{ئ} the second-person plural verb ending \textit{-əy}. A wrong yeh letter at the end of a word therefore changes gender, number, case or person.

In practice these distinctions are not applied consistently, and conventions for word-internal yeh vary as well. The reference transcripts in our own test sets use the five letters in different proportions at the ends of words (Section~\ref{sec:res-ortho}). Transcribers bring their own conventions to a speech corpus, and a recognition system learns the conventions of its training transcripts. When the two differ, WER counts the difference as recognition error even when the system heard the word correctly. Section~\ref{sec:res-ortho} measures how large this effect is.

%% file: sections/04_data.tex
\section{Data}
\label{sec:data}

Table~\ref{tab:data} summarises the four test sets. All audio is resampled to 16~kHz.

\input{tables/data}

\subsection{Read speech: FLEURS}
\label{sec:fleurs}

The read-speech reference is the Pashto test split of FLEURS \citep{Conneau2022FLEURS} (configuration \texttt{ps\_af}): 512 utterances, 1.76~h. Native speakers read Pashto translations of English sentences from the FLoRes-101 benchmark, which draws on Wikimedia sources, so the material is formal written Pashto with place names, personal names and a few English words. FLEURS does not release speaker identities. Its 512 test utterances are readings of 287 sentences, 175 of them read more than once, so FLEURS intervals resample sentences. FLEURS training data were used by six of the Pashto fine-tunes (Section~\ref{sec:systems}) and, according to their documentation, by MMS-1B and OmniASR, so FLEURS is in-domain for eight of the eleven systems. SeamlessM4T's training data are not documented per dataset.

\subsection{Unscripted speech: the Omnilingual ASR Corpus}
\label{sec:omni}

The unscripted test material comes from the Omnilingual ASR Corpus \citep{OmniASR2025}, released under CC-BY-4.0. Native speakers answered survey-style prompts (for example, ``Do you prefer to drink water from the tap or bottled water? Why?'') in unscripted monologues, and the recordings were transcribed verbatim, with tags for hesitations, noise, laughter and unintelligible stretches. The corpus has three Pashto configurations, labelled with ISO~639-3 codes: Southern Pashto (\texttt{pbt\_Arab}), Northern Pashto (\texttt{pbu\_Arab}) and Central Pashto (\texttt{pst\_Arab}). Each has about 900 training, 300 development and 300 test clips. In every variety the development and test splits each come from two speakers and the training split from six or seven, and no speaker appears in more than one split. The transcripts follow the speakers' own pronunciation in places (for example \ps{اغه} for standard \ps{هغه} `that') and mix spelling conventions, a point Section~\ref{sec:res-ortho} returns to. We call this material \emph{unscripted speech}: speakers choose their own words and the recordings contain hesitations, repetitions and self-repairs, but each is a prompted monologue rather than a conversation. We call the three labels \emph{varieties} and use them as released, since the corpus does not record where its speakers come from.

Speaker identifiers are numbered within each configuration, so the same identifier in two varieties need not be the same person. One identifier, \texttt{spk21}, appears in the training split of all three varieties; we cannot tell from the release whether it is one speaker or three.

\subsection{Sampling}
\label{sec:sampling}

Only OmniASR among the evaluated systems was trained on this corpus. For every other system all three splits are unseen, so we evaluate on all of them. The official test splits alone would give two speakers per variety, too few to separate a difference between varieties from a difference between two people. We therefore sample 40 clips per speaker from all three splits, with a fixed seed per speaker, which gives every speaker equal weight. The sample has 1,205 clips, 9.29~h and 31 speakers (one Southern speaker, \texttt{spk03}, has only 5 clips in the release). Section~\ref{sec:res-speakers} uses 29 speakers: \texttt{spk03} and the Southern \texttt{spk21} (whose clips are almost all flagged, Section~\ref{sec:mismatch}) fall below 20 usable clips. OmniASR is scored on the 80 test-split clips per variety only (Table~\ref{tab:testsplit}).

\subsection{Transcript mismatches}
\label{sec:mismatch}

The corpus release was already filtered for misaligned audio--text pairs, deliberately lightly \citep{OmniASR2025}. Even so, reading outputs for the worst-scoring Southern speaker showed transcripts that describe different content from the audio. We therefore applied one rule to every test set. An utterance is flagged as a likely transcript mismatch when every system not trained on the corpus has a character error rate above 50\% on it, provided at least three such systems were scored on it. A single system with a low error rate is enough to keep an utterance. The rule flags 46 utterances (Table~\ref{tab:data}). Forty are Southern, and 37 of those are from \texttt{spk21}, 37 of that speaker's 40 sampled clips. Three are FLEURS utterances. Headline results exclude flagged utterances; the released results also report every figure with them included. We set the 50\% threshold after inspecting \texttt{spk21}. The author then listened to all 46 flagged clips, shown only the audio and the reference, and classified whether the reference describes what the speaker says. The audit classified none as matching and 8 as describing different speech. It classified the other 38 as partial matches, but in most of them only isolated words or short stretches match the reference, often out of order; for 25 the annotator noted that half or more of what was said is missing from the transcript. The clearest exceptions are three clips in which speech and reference agree apart from a run of words: one speaker counts the items of a list aloud and the reference leaves out the counting words, and in two FLEURS readings of the same sentence the speaker changed the word order. A reference that does not record what was said makes WER a measure of the transcript rather than of the system, so we exclude all 46 clips from the headline results. We also exclude them from the speaker analyses, where they would count transcript errors against the speaker. Because the clips were selected for being bad, the audit says nothing about how often transcripts in the corpus as a whole are wrong. Moving the threshold to 40\% or 60\% changes any system's clean WER on any test set by at most 0.6 points (Table~\ref{tab:sensitivity}). Keeping every clip leaves the ranking of systems unchanged on all four test sets. It raises Southern WER by up to 4.5 points and changes WER on the other test sets by at most 0.3 (Table~\ref{tab:allclips}). Table~\ref{tab:policies} repeats the main comparisons with only the 8 different-speech clips removed and with none removed. The ranking reversals between read and unscripted speech hold under all three policies. Two secondary results do not: the improvement of \texttt{pashto-asr-v3} from FLEURS to unscripted speech, and \texttt{BuzzASR-large-v3}'s lead over it after yeh folding, are no longer significant when the partial matches are kept. Keeping them also widens the Southern--Central gap by about 4 points, which is error in the transcripts, not in recognition.

%% file: tables/data.tex
\begin{table}[tbp]
\centering
\small

\caption{Evaluation data. Omnilingual clips are sampled at 40 per speaker across the train, dev and test splits (fixed seed). Flagged: clips flagged as transcript mismatches by the rule and checked in the author's audit, removed from headline results (Section~\ref{sec:mismatch}). Hours do not sum exactly because of rounding.}
\label{tab:data}
\begin{tabular}{llrrrr}
\toprule
Test set & Style & Clips & Hours & Speakers & Flagged \\
\midrule
FLEURS & read & 512 & 1.76 & -- & 3 \\
Southern & unscripted & 405 & 3.17 & 11 & 40 \\
Northern & unscripted & 400 & 3.05 & 10 & 2 \\
Central & unscripted & 400 & 3.06 & 10 & 1 \\
\bottomrule
\end{tabular}
\end{table}

%% file: sections/05_systems.tex
\section{Systems and inference}
\label{sec:systems}

\subsection{Systems}

Table~\ref{tab:systems} lists the eleven systems. Four are multilingual models released with Pashto support: SeamlessM4T-v2-large \citep{SeamlessCommunication2023}, MMS-1B \citep{Pratap2023MMS}, OmniASR-CTC-300M-v2 \citep{OmniASR2025} and Whisper large-v3 \citep{Radford2023Whisper}. The documented Whisper training data contain 63 hours of Pashto speech paired with English translations and no Pashto transcripts \citep[Appendix~E]{Radford2023Whisper}; large-v3 added further data that is not documented per language. Whisper has therefore heard Pashto and has a Pashto transcription mode, but its documented training data contain no written Pashto. The other five are the publicly available Pashto fine-tuned models evaluated in our earlier preprint \citep{Rahman2026Benchmark}. All five were trained and released by the author between 2022 and 2025. To check that the findings do not depend on the author's models, we add two recent third-party Pashto fine-tunes from Hugging Face. Neither model card mentions the Omnilingual corpus. \texttt{BuzzASR/pashto} \citep{Singh2026BuzzASR} is Whisper large-v3 fine-tuned on FLEURS and Common Voice~25, according to its model card. \texttt{Adnan666/whisper-small-pashto-stage2-v2} is a Whisper small model fine-tuned in stages. Its card names no training data; an earlier stage is named as trained on Common Voice~24 only, and the final stage's training log implies about 2,530 clips per epoch, the size of the FLEURS Pashto training split. Every system is evaluated as released, with no further training, and the same inference and scoring apply to all of them.

Model cards give incomplete training details, so for four of the author's fine-tunes with a published training log we recovered the training-set size from it (optimisation steps $\times$ batch size $\div$ epochs). Three used FLEURS alone: \texttt{w2v-b2-aug} used about 2,730 clips (FLEURS train plus validation), \texttt{xls-r-300m-ps} about 2,530 and \texttt{pashto-asr-base} about 2,690. \texttt{pashto-asr-v3} used about 3,960 clips from FLEURS combined with Common Voice~17 (the card does not name its data; the author's records do). \texttt{ps\_base\_l1} was trained on Common Voice~20 \citep{Rahman2026PashtoCV}. None of the fine-tuned systems saw the Omnilingual corpus, as far as their documentation shows.

\begin{table}[tbp]
\centering
\footnotesize
\setlength{\tabcolsep}{3pt}
\caption{Evaluated systems. Training data for the fine-tuned models is recovered from training logs where the model card is silent.}
\label{tab:systems}
\begin{tabular}{p{3.6cm}p{3.3cm}rp{4.4cm}}
\toprule
System & Architecture & Parameters & Pashto training data \\
\midrule
SeamlessM4T-v2 \citep{SeamlessCommunication2023} & W2V-BERT 2.0 encoder, seq2seq & 2.3B & multilingual (not documented per language) \\
MMS-1B \citep{Pratap2023MMS} & wav2vec 2.0, CTC + adapter & 1B & multilingual, incl.\ FLEURS; Pashto adapter \\
OmniASR-CTC \citep{OmniASR2025} & wav2vec 2.0, CTC & 0.3B & multilingual, incl.\ FLEURS and the Omnilingual train split \\
Whisper large-v3 \citep{Radford2023Whisper} & Transformer seq2seq & 1.55B & documented: 63 h Pashto speech with English translations, no Pashto transcripts \\
\texttt{pashto-asr-v3} \citep{PashtoW2VBERT2024} & W2V-BERT 2.0, CTC & 0.6B & FLEURS + Common Voice 17 ($\approx$3,960 clips) \\
\texttt{w2v-b2-aug} \citep{PashtoW2VBERTAug2024} & W2V-BERT 2.0, CTC & 0.6B & FLEURS train+validation, augmented \\
\texttt{xls-r-300m-ps} \citep{PashtoXLSR2024} & XLS-R, CTC & 0.3B & FLEURS train \\
\texttt{pashto-asr-base} \citep{PashtoASRBase2024} & Whisper base, seq2seq & 74M & FLEURS \\
\texttt{ps\_base\_l1} \citep{PashtoWhisper2024} & Whisper base, seq2seq & 74M & Common Voice 20 \\
\texttt{BuzzASR-large-v3} \citep{Singh2026BuzzASR} & Whisper large-v3, seq2seq & 1.55B & FLEURS + Common Voice 25 (model card) \\
\texttt{Adnan-small-s2} (third party) & Whisper small, seq2seq & 0.24B & Common Voice 24, then FLEURS (from model names and training log) \\
\bottomrule
\end{tabular}
\end{table}

\subsection{Inference protocol}
\label{sec:inference}

Every system receives the same input. Utterances longer than 30~s (16\% of the Omnilingual sample; median clip length 26~s, maximum 116~s) are cut into chunks of at most 30~s. Each cut falls at the quietest 100~ms frame within the last 5~s of the window, and the chunk transcripts are joined with a space. No system uses its own long-form or pipeline chunking. Decoding is greedy for every system, so no system gains from a larger search. Whisper-family models receive the Pashto language token and the transcription task, with output capped at 444 new tokens per chunk. The cap is the decoder's own limit of 448 tokens minus the prompt, so it binds only on looping outputs, and it is the same for all Whisper-family systems. The oldest fine-tune, \texttt{pashto-asr-base}, has no language and task maps in its configuration; we rebuild them from its tokenizer. The tokenizer files of \texttt{Adnan-small-s2} were saved by a newer library version and do not load in ours, so it uses the unchanged Whisper small tokenizer. Table~\ref{tab:langcodes} lists the language setting each system receives. MMS-1B has no \texttt{pbt} or \texttt{pbu} adapter, so it uses the generic Pashto adapter \texttt{pus}. SeamlessM4T supports only one Pashto code, \texttt{pbt} (Southern Pashto), so it receives \texttt{pbt} for every variety; a variety-matched setting is not available. If this favours any variety it is Southern, which nonetheless gives SeamlessM4T its highest WER. OmniASR's CTC model ignores the language code. Apart from SeamlessM4T's single code, no system receives information about the variety.

\begin{table}[tbp]
\centering
\small
\caption{Language setting given to each system at inference.}
\label{tab:langcodes}
\begin{tabular}{ll}
\toprule
System & Language setting \\
\midrule
Whisper large-v3 and the four Whisper fine-tunes & language token \texttt{<|ps|>}, task \texttt{transcribe} \\
SeamlessM4T-v2 & target language \texttt{pbt} (its only Pashto code) \\
MMS-1B & adapter \texttt{pus} (no \texttt{pbt} or \texttt{pbu} adapter) \\
OmniASR-CTC & none (the CTC model ignores the code) \\
W2V-BERT~2.0 and XLS-R fine-tunes & none (Pashto-only models) \\
\bottomrule
\end{tabular}
\end{table}

All inference ran on one Apple M4 Pro (48~GB) through PyTorch's Metal backend in float32. We disabled PyTorch's fused scaled-dot-product attention in favour of the plain implementation: with variable input lengths the fused path leaked about 0.2~GB of GPU memory per utterance and exhausted memory within a few hundred utterances. The two implementations compute the same function. Processing took from 0.02 times real time (OmniASR) to 0.34 (\texttt{BuzzASR-large-v3}), about 15 hours for all systems. Every hypothesis is released with the evaluation code and the library versions used (\texttt{code/environment.txt}).

%% file: sections/06_scoring.tex
\section{Scoring}
\label{sec:scoring}

\subsection{Normalisation levels}
\label{sec:norm}

References and hypotheses pass through the same normaliser at one of three levels, each adding to the one before.

\textbf{Basic} applies Unicode NFC; removes bracketed tags (including misspelt ones such as \texttt{<hestation>}), Arabic diacritics, the tatweel, zero-width joiners and non-joiners, and digits; replaces punctuation and symbols with spaces; lowercases Latin script; and collapses whitespace. All headline figures use this level. Because digits are deleted, a number written with numerals in the reference cannot be scored, and a system that writes it out as words is charged with insertions. This affects 72 FLEURS and 14 Omnilingual references; Table~\ref{tab:policies} repeats the main comparisons without them.

\textbf{Variants} also maps code points that look like Pashto letters but belong to Arabic, Persian or Urdu onto the Pashto letter: Arabic kaf \ps{ك} to \ps{ک}, alef maksura \ps{ى} to \ps{ی}, Persian gaf \ps{گ} to Pashto \ps{ګ}, and the heh and alef variants to their plain forms.

\textbf{Yeh} also merges the five yeh letters \ps{ي}, \ps{ی}, \ps{ې}, \ps{ۍ} and \ps{ئ} into one. These letters carry grammatical distinctions in standard Pashto (Section~\ref{sec:background}), so this level erases real information. We use it only to measure how much error sits in these letters, never as a reporting level.

\subsection{Metrics}
\label{sec:metrics}

WER and CER are computed at corpus level, as total edits over total reference words or characters, with jiwer~4.0. We also report the substitution, deletion and insertion rates, and a repeat-capped WER in which any word repeated more than three times in a row in a hypothesis is cut to three repetitions. The capped figure shows how much a system's WER depends on a few runaway outputs; it is not a replacement for WER.

Two measures describe the output script and language. The script fidelity rate (SFR) \citep{Rahman2026SFR} is the share of countable output characters that belong to the expected script, here Arabic, with digits ignored. Because Pashto, Persian and Urdu share that script, SFR cannot tell them apart. We therefore add \emph{Pashto-letter recall}: among utterances whose reference contains at least one Pashto-specific letter (\ps{ټ ډ ړ ڼ ښ ږ ځ څ ې ۍ}), the share whose output also contains one. The set leaves out the Pashto gaf \ps{ګ}, because everyday Pashto text often writes it with the Persian \ps{گ}, so its absence says little about the language; the set is the same as in \citet{Rahman2026SFR}. Both measures are computed on the same clean subset as WER. We also report the share of outputs that contain letters used in Urdu but not in Pashto (\ps{ٹ ڈ ڑ ں ے ہ ھ}).

\subsection{Uncertainty and tests}
\label{sec:stats}

Confidence intervals are 95\% percentile intervals from a cluster bootstrap with 1,000 resamples. On Omnilingual data the cluster is the speaker, since clips from one speaker are not independent; on FLEURS, where speaker identities are unavailable, it is the sentence, since most sentences are read more than once. Hypothesis tests use 2,000 resamples. Comparisons of two systems on the same test set are paired: each resample draws clusters once and recomputes both systems' WER on the same clips. Comparisons between test sets (read against unscripted, one variety against another) resample each side independently. The $p$-value is twice the smaller tail of the bootstrap distribution of the difference.

We group tests into three families and apply the Holm correction within each: system pairs (35 tests), read against unscripted (10) and variety pairs (30). With 2,000 resamples the smallest attainable $p$ is 0.0005. After Holm correction this puts a floor of about 0.018 under the system-pair family, so we report corrected results as significant or not at the 0.05 level rather than as exact $p$-values. OmniASR is excluded from all tests because it was trained on the corpus.

\subsection{Native-speaker annotation}
\label{sec:annot}

Yeh folding cannot tell whether a yeh-only substitution is the system's error or the reference's. To separate the two, we ran a blind, author-led audit in which a native Pashto speaker judged 300 yeh-only substitutions. They came from the four systems that were strongest when the sample was drawn, before the two third-party systems were added (SeamlessM4T, \texttt{pashto-asr-v3}, \texttt{w2v-b2-aug} and MMS-1B; below, the four audited systems): 75 from each test set, at most 10 per Omnilingual speaker, drawn with a fixed seed from the clean subset. For each item the annotator heard the clip, saw the reference sentence with the word marked, and chose between two spellings, A and B, shown in random order. One was the reference and the other the system's output, and the annotator was not told which. The labels were: A matches the audio, B matches the audio, both are acceptable spellings, neither matches, or cannot tell. The annotator also marked whether the reference spelling of the word was itself wrong or non-standard, and typed the correct form where possible. Twenty items were repeated at the end to measure self-agreement, reported as raw agreement and Cohen's $\kappa$ over the outcomes defined in Section~\ref{sec:res-ortho}. The annotator is the author, a native speaker. The blind A/B design limits the bias this could introduce, but with one annotator the audit is exploratory evidence about the split, not a validated decomposition. All labels and clip identifiers are released so that others can check them. Shares are reported with 95\% intervals that resample clips, since some clips contribute two items.

%% file: sections/07_results.tex
\section{Results}
\label{sec:results}

\subsection{Overall}
\label{sec:res-overall}

\begin{figure}[tbp]
\centering
\includegraphics[width=0.72\linewidth]{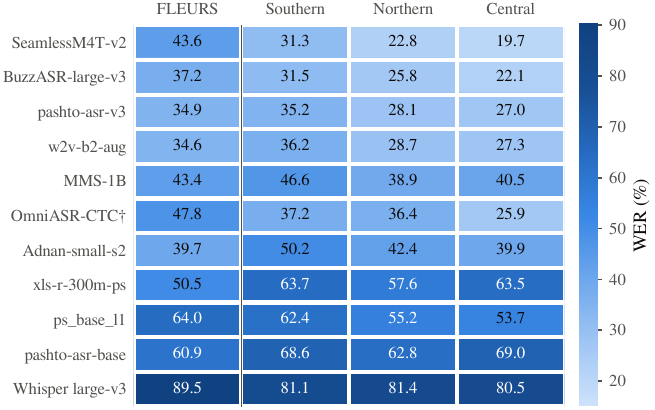}
\caption{WER (\%) by system and test set, basic normalisation, flagged clips removed. Darker is worse. The line separates read speech (FLEURS) from the three unscripted varieties. $^\dagger$OmniASR was trained on the Omnilingual corpus; its unscripted cells use the test split only.}
\label{fig:heatmap}
\end{figure}

Table~\ref{tab:main} gives WER and CER for every system on the four test sets, and Figure~\ref{fig:heatmap} shows the WER as a heatmap. On FLEURS the two W2V-BERT~2.0 fine-tunes are best (34.6 and 34.9\% WER). Below, the four strongest systems are the four with the lowest pooled unscripted WER: SeamlessM4T, \texttt{BuzzASR-large-v3}, \texttt{pashto-asr-v3} and \texttt{w2v-b2-aug}. On all three unscripted varieties SeamlessM4T is best, at 19.7\% (Central), 22.8\% (Northern) and 31.3\% (Southern), followed by the third-party \texttt{BuzzASR-large-v3} at 22.1, 25.8 and 31.5\%. Whisper large-v3 stays above 80\% everywhere. WER and CER rank SeamlessM4T differently. On FLEURS its CER (21.1\%) is worse than that of OmniASR and \texttt{xls-r-300m-ps}, which both have higher WER; on the 240 shared test clips it has the lowest WER but a higher CER than the two W2V-BERT~2.0 fine-tunes (Table~\ref{tab:testsplit}). SeamlessM4T's CER is high relative to its WER: its word errors differ from the reference in more characters than those of the CTC systems.

\input{tables/main_results}

The figures reproduce our earlier preprint \citep{Rahman2026Benchmark} on FLEURS within 1.3 points for eight of the nine systems the two studies share (Table~\ref{tab:reproduction}). The exception, \texttt{ps\_base\_l1} at 64.2\% against 59.0\% on all 512 utterances, comes from runaway decoding on a few utterances (Section~\ref{sec:res-repeat}).

\subsection{Read against unscripted speech}
\label{sec:res-read}

\begin{figure}[tbp]
\centering
\includegraphics[width=1.0\linewidth]{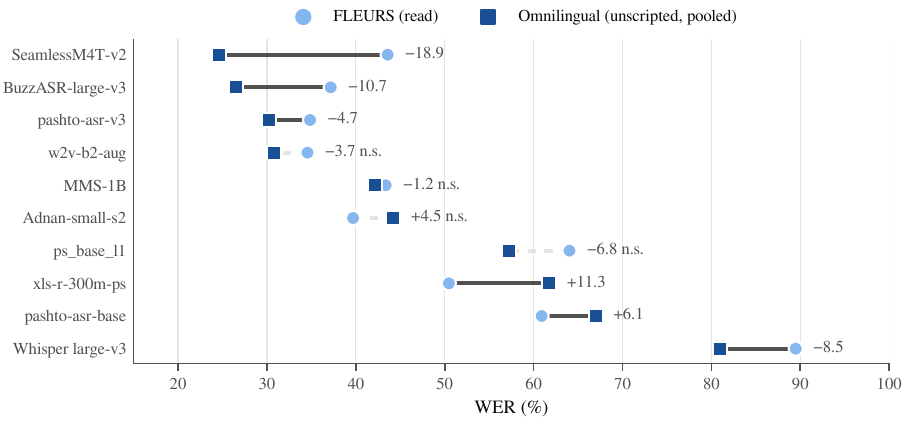}
\caption{WER on FLEURS (circles) and on pooled unscripted speech (squares) for each system, ordered by unscripted WER. Labels give the change from read to unscripted speech; dashed connectors and n.s.\ mark changes that are not significant after Holm correction.}
\label{fig:read}
\end{figure}

Read-speech results do not predict unscripted-speech results (Table~\ref{tab:read}, Figure~\ref{fig:read}). WER is lower on unscripted speech than on FLEURS by 18.9 points for SeamlessM4T, 10.7 for \texttt{BuzzASR-large-v3}, 8.5 for Whisper large-v3 (whose output is not Pashto on either test set, so its change says little) and 4.7 for \texttt{pashto-asr-v3}; the last is not significant if the partially matching flagged clips are kept (Table~\ref{tab:policies}). It is higher by 11.3 points for \texttt{xls-r-300m-ps} and 6.1 for \texttt{pashto-asr-base}. The changes for the other four systems are not significant after correction. FLEURS and the Omnilingual sample differ in content, recording conditions and transcription conventions as well as speaking style, so these changes describe how each system's FLEURS score transfers to unscripted speech, not an effect of spontaneity alone.

\input{tables/read_vs_spont}

Table~\ref{tab:pairs} shows the ranking change directly. SeamlessM4T is 8.7 and 9.0 points worse than the two W2V-BERT~2.0 fine-tunes on FLEURS, and 5.5 and 6.2 points better on pooled unscripted speech; all four differences are significant. About 2 points of each FLEURS deficit come from the 72 FLEURS references that contain numerals, which the normaliser cannot score (Section~\ref{sec:norm}): without them the deficits are 6.6 and 7.1 points, still significant, and the unscripted leads are unchanged (Table~\ref{tab:policies}). Its advantage holds on Northern and Central speech separately but does not survive correction on Southern speech alone. The third-party \texttt{BuzzASR-large-v3} repeats the pattern against the author's best model: it is 2.3 points worse than \texttt{pashto-asr-v3} on FLEURS and 3.7 points better on pooled unscripted speech, both significant. On unscripted speech SeamlessM4T and \texttt{BuzzASR-large-v3} cannot be separated (pooled difference 1.8 points, not significant), although SeamlessM4T is 6.4 points worse on FLEURS. On these data, choosing a Pashto system by its FLEURS score would pick the wrong one for unscripted speech. Part of the change is orthographic. With yeh letters folded, SeamlessM4T's pooled lead falls to 3.1 points over \texttt{pashto-asr-v3} (no longer significant after correction) and 4.3 over \texttt{w2v-b2-aug} (still significant). \texttt{BuzzASR-large-v3}'s lead over \texttt{pashto-asr-v3} falls to 2.8 points (still significant, but not if the partially matching flagged clips are kept; Table~\ref{tab:policies}). SeamlessM4T's FLEURS deficits grow to 9.4 and 9.6 points, and \texttt{BuzzASR-large-v3}'s falls to 2.0 points (still significant).

\input{tables/model_pairs}

Our earlier preprint attributed the small cross-domain loss of \texttt{w2v-b2-aug} to data augmentation, by comparison with \texttt{pashto-asr-v3} \citep{Rahman2026Benchmark}. The two models differ in more than augmentation: \texttt{pashto-asr-v3} also used Common Voice~17 data and nearly twice as many training steps (Section~\ref{sec:systems}), so that comparison cannot isolate augmentation, and we withdraw the claim. The difference between the two models on FLEURS is not significant, and \texttt{w2v-b2-aug} is 0.7 points worse on pooled unscripted speech.

OmniASR was trained on the Omnilingual training split, yet on the held-out test split it is not the best system: its 34.0\% WER is 6.1 points behind SeamlessM4T and about 4 points behind both W2V-BERT~2.0 fine-tunes on the same 240 clips (Table~\ref{tab:testsplit}). Its FLEURS WER of 47.8\% matches the 48.0\% we reported earlier.

\input{tables/test_split}

\subsection{Orthography}
\label{sec:res-ortho}

\begin{figure}[tbp]
\centering
\includegraphics[width=1.0\linewidth]{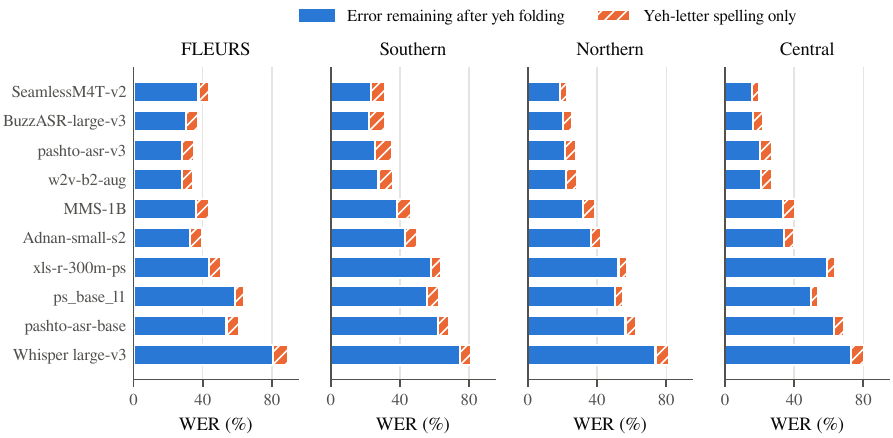}
\caption{Each bar is a system's WER. The hatched segment is the part that disappears when the five yeh letters are merged, that is, error that lies only in the choice of yeh letter.}
\label{fig:ortho}
\end{figure}

Merging the five yeh letters lowers WER by 3.8 to 9.5 points for every system on every test set, except OmniASR on Central speech (3.1 points) (Figure~\ref{fig:ortho}; per-system ranges in Table~\ref{tab:ortho}, Appendix~\ref{app:ortho}). For the four strongest systems, 18 to 33\% of all word substitutions differ from the reference only in a yeh letter: for example 21.7\% on FLEURS and 28.5 to 30.8\% on unscripted speech for \texttt{pashto-asr-v3}. Folding non-Pashto look-alike code points changes WER by at most 0.1 points for every system except Whisper large-v3 (0.7). The error lies in the choice among genuine Pashto letters, not in code-point variation.

The most frequent confusions are \ps{ې} against \ps{ی} inside words and \ps{ي}, \ps{ی} and \ps{ې} at the ends of words. Word-final positions account for 35 to 79\% of yeh-only substitutions for the four strongest systems, more on Southern than on Central speech. These are the positions where Pashto marks gender, number, case and person, and they match the word-final suffix confusion reported for fine-tuned Whisper models on Common Voice \citep{Rahman2026Whisper}.

Part of this error lies in the references. Table~\ref{tab:finalyeh} shows the distribution of word-final yeh letters. Southern transcripts end 28.5\% of yeh-final words with \ps{ی}, against 11.7 to 15.3\% in FLEURS, Northern and Central transcripts. The strongest systems write much the same distribution on every test set (SeamlessM4T ends 11.6 to 13.0\% of yeh-final words with \ps{ی}). A system trained on one convention is therefore penalised wherever the transcribers followed another. Whisper large-v3 writes every word-final yeh as \ps{ی}, the Persian convention. English words play no measurable part: FLEURS references contain 88 Latin-script words among 13,076, and the Omnilingual sample contains 3.

Folding cannot say which side is wrong; the native-speaker audit can (Table~\ref{tab:annotation}; method in Section~\ref{sec:annot}). Of the 279 judged yeh-only substitutions (21 of the 300 items were labelled `neither matches' or `cannot tell' and are excluded), 62.0\% [56.1, 67.9] are real errors: the reference spelling matches the audio and the system wrote a different ending. Another 34.4\% [28.6, 40.4] lie on the reference side, where the system's spelling matches what was said, and 3.6\% are spellings the annotator accepts either way. Yeh folding therefore overstates the share of error that is spelling. About a third of what it removes is reference-side; the rest is systems getting Pashto's grammatical endings wrong. If the sample's proportions hold generally, yeh differences that are not recognition errors (reference-side or free variation) account for roughly 1.6 to 5.0 points of WER for the four audited systems, applying each system's own audit shares to its folding reduction: 2.4 to 5.0 for SeamlessM4T, 2.4 to 3.4 for \texttt{pashto-asr-v3}, 2.5 to 3.3 for \texttt{w2v-b2-aug} and 1.6 to 2.0 for MMS-1B, against the 3.8 to 9.5 points that folding removes for them. The per-system shares rest on 110 to 137 items each.

\input{tables/annotation}

The split depends on the test set and the system. Real errors are 80.0\% of Central items but only 51.4\% of Southern items, and the annotator judged the reference spelling itself non-standard for 38.7\% of Southern items against 5.3\% of Central ones. For SeamlessM4T, 57.8\% of its yeh-only substitutions are reference-side, against 20.3\% for MMS-1B and about a third for the W2V-BERT~2.0 fine-tunes. SeamlessM4T writes the most standard yeh spelling of the four, which fits the finding that part of its lead on unscripted speech is orthographic (Section~\ref{sec:res-read}). The annotator agreed with their own earlier label on 16 of the 20 repeated items (Cohen's $\kappa = 0.64$).

\input{tables/final_yeh}

\subsection{Varieties and speakers}
\label{sec:res-speakers}

At basic normalisation Southern speech has the highest WER for nine of the ten systems that output Pashto (the exception is \texttt{pashto-asr-base}). Southern exceeds Central by 8.2 to 11.6 points for the four strongest systems, and the difference is significant after correction for these four and for \texttt{Adnan-small-s2} (Table~\ref{tab:varieties}). No Southern--Northern or Northern--Central difference survives correction for any system.

\input{tables/varieties}

Much of the Southern gap is orthographic. After yeh folding, the Southern--Central gap falls to 5.5 to 7.4 points for the four strongest systems, and only the difference for \texttt{w2v-b2-aug} remains significant. Most of the reduction comes from the ends of words, where Southern references use \ps{ی} more often than the others (Table~\ref{tab:finalyeh}): folding the yeh letters at word ends only removes 36 to 51\% of the gap for the four strongest systems, more than folding them everywhere (25 to 39\%), because word-internal folding lowers Central WER more than Southern. The native-speaker audit points the same way: 47.2\% of Southern yeh-only substitutions lie on the reference side, against 14.7\% for Central, and Southern reference spellings are judged non-standard seven times as often (Table~\ref{tab:annotation}). The evidence therefore supports a difference in how the Southern data were transcribed, and does not establish that Southern Pashto is harder to recognise.

\begin{figure}[tbp]
\centering
\includegraphics[width=1.0\linewidth]{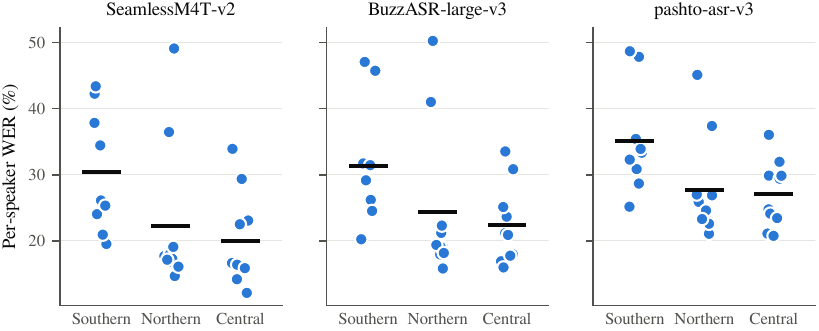}
\caption{Per-speaker WER for SeamlessM4T, \texttt{BuzzASR-large-v3} and \texttt{pashto-asr-v3}. Each dot is one speaker (clean clips, at least 20 per speaker); bars mark the variety mean. Speakers of one variety spread more widely than the variety means differ.}
\label{fig:speakers}
\end{figure}

Speakers vary more than varieties do (Figure~\ref{fig:speakers}; summary statistics in Table~\ref{tab:speakers}, Appendix~\ref{app:speakers}). For the systems that output Pashto, variety explains between 10 and 26\% of the variance in per-speaker WER ($\eta^2$ from 0.10 to 0.26); the rest lies between speakers of the same variety. Within a single variety the best and worst speakers differ by 15.2 to 42.5 points. Differences between speakers here include differences in recording conditions and, as \texttt{spk21} shows, in transcription, so they are not purely acoustic. With two speakers per variety in the official test splits, a comparison of varieties would mostly compare individuals.

\subsection{Script and language}
\label{sec:res-script}

\begin{figure}[tbp]
\centering
\includegraphics[width=1.0\linewidth]{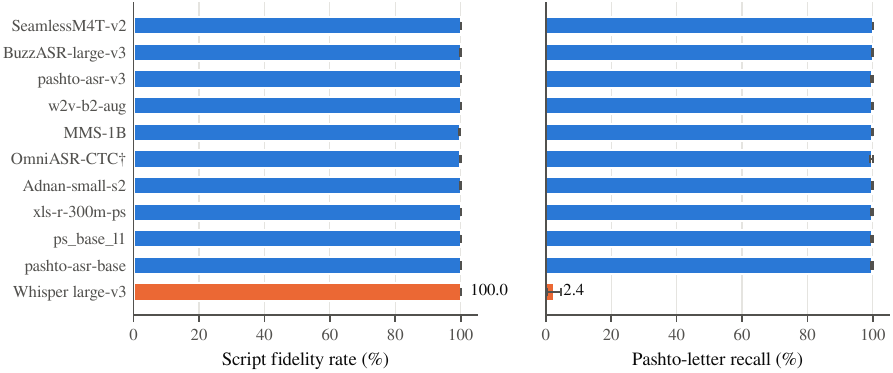}
\caption{Script fidelity rate (left) and Pashto-letter recall (right), mean over the four test sets with the range as whiskers. Script fidelity is near 100\% for every system, including Whisper large-v3, whose output almost never contains a Pashto-specific letter.}
\label{fig:script}
\end{figure}

Every system writes Arabic script almost exclusively: SFR is above 99.6\% for all eleven (Table~\ref{tab:script}, Figure~\ref{fig:script}). SFR therefore does not separate Whisper large-v3 from the rest, although Whisper is not writing Pashto. Its Pashto-letter recall is 0.4 to 4.8\%: when the reference contains a Pashto-specific letter, Whisper's output almost never does. Between 21 and 41\% of its outputs contain letters used in Urdu but not in Pashto, and it ends every yeh-final word with \ps{ی} (Section~\ref{sec:res-ortho}). Every other system has Pashto-letter recall of 99.2\% or higher and puts Urdu-only letters in at most 0.8\% of outputs. This fits Whisper's documented training data, which pair its 63 hours of Pashto speech with English translations and contain no written Pashto \citep[Appendix~E]{Radford2023Whisper}. Asked to transcribe Pashto, it appears to fall back on the orthography of related languages it has seen written. The letter evidence shows Persian- and Urdu-style spelling; it does not identify the language Whisper is producing, which would need a language identifier for text.

\input{tables/script_language}

\subsection{Runaway decoding}
\label{sec:res-repeat}

The two Whisper base fine-tunes sometimes get stuck repeating one word or character, producing output more than twice as long as the reference: \texttt{ps\_base\_l1} on 16 utterances and \texttt{pashto-asr-base} on 12 (Table~\ref{tab:repeat}). Four other sequence-to-sequence systems have 3 or 4 such outputs, and capping changes their WER by 0.3 points or less. The CTC systems never do. One such utterance can move a corpus WER figure by several points. On FLEURS a single utterance in which \texttt{ps\_base\_l1} produced 416 extra words adds 3.2 points to its WER. Removing the five worst utterances brings its WER on the full FLEURS set from 64.2 to 59.9\%. Which utterances run away depends on small numerical differences in decoding; our earlier run on a different GPU at half precision reported 59.0\%. Capping repeats lowers the WER of the two fine-tunes by 1.7 to 3.8 points and changes every other system by 0.3 points or less.

\input{tables/repetition}

%% file: tables/main_results.tex
\begin{table}[tbp]
\centering
\footnotesize
\setlength{\tabcolsep}{4pt}
\caption{WER with 95\% bootstrap interval, and CER (\%), basic normalisation, flagged clips removed. Intervals resample utterances (FLEURS) or speakers (Omnilingual).}
\label{tab:main}
\begin{tabular}{lcccc}
\toprule
System & FLEURS & Southern & Northern & Central \\
\midrule
SeamlessM4T-v2 & 43.6 [41.6, 45.9] / 21.1 & 31.3 [26.0, 36.9] / 13.2 & 22.8 [16.7, 30.7] / 9.7 & 19.7 [16.3, 23.6] / 8.2 \\
BuzzASR-large-v3 & 37.2 [35.6, 38.8] / 14.8 & 31.5 [27.0, 37.4] / 10.6 & 25.8 [18.6, 34.8] / 9.5 & 22.1 [19.3, 25.4] / 7.7 \\
pashto-asr-v3 & 34.9 [33.5, 36.4] / 13.2 & 35.2 [31.3, 40.3] / 11.8 & 28.1 [23.9, 33.2] / 9.0 & 27.0 [24.4, 29.6] / 9.0 \\
w2v-b2-aug & 34.6 [33.1, 36.1] / 13.2 & 36.2 [32.3, 41.6] / 12.0 & 28.7 [24.6, 33.5] / 9.0 & 27.3 [25.0, 29.8] / 9.0 \\
MMS-1B & 43.4 [41.8, 44.9] / 16.0 & 46.6 [42.6, 51.9] / 15.7 & 38.9 [33.4, 45.2] / 12.9 & 40.5 [36.6, 44.3] / 13.5 \\
OmniASR-CTC$^\dagger$ & 47.8 [46.3, 49.3] / 17.9 & 37.2 [34.5, 40.7] / 13.0 & 36.4 [25.0, 45.0] / 11.4 & 25.9 [24.9, 26.9] / 8.1 \\
Adnan-small-s2 & 39.7 [38.0, 41.5] / 17.6 & 50.2 [45.8, 55.9] / 32.5 & 42.4 [34.3, 51.0] / 26.1 & 39.9 [35.7, 44.0] / 25.5 \\
xls-r-300m-ps & 50.5 [48.9, 52.1] / 19.4 & 63.7 [60.1, 68.6] / 24.4 & 57.6 [50.0, 65.6] / 21.7 & 63.5 [59.0, 67.5] / 24.4 \\
ps\_base\_l1 & 64.0 [59.1, 72.1] / 32.6 & 62.4 [56.8, 69.0] / 34.8 & 55.2 [45.3, 65.1] / 30.6 & 53.7 [45.5, 62.0] / 30.6 \\
pashto-asr-base & 60.9 [58.1, 64.6] / 28.3 & 68.6 [64.4, 73.4] / 29.9 & 62.8 [56.7, 68.5] / 26.3 & 69.0 [63.6, 74.2] / 31.3 \\
Whisper large-v3 & 89.5 [88.3, 90.8] / 34.9 & 81.1 [79.2, 83.5] / 31.3 & 81.4 [78.8, 84.3] / 30.4 & 80.5 [78.1, 82.8] / 30.1 \\
\bottomrule
\end{tabular}
\par\smallskip\parbox{0.95\linewidth}{\footnotesize $^\dagger$OmniASR was trained on the Omnilingual corpus; its Omnilingual columns use the 80 test-split clips per variety (2 speakers), are not comparable with the other rows, and OmniASR is excluded from all significance tests.}
\end{table}

%% file: tables/read_vs_spont.tex
\begin{table}[tbp]
\centering
\small

\caption{FLEURS (read) against pooled Omnilingual (unscripted) WER. Change = unscripted minus read; negative means lower WER on unscripted speech. Independent bootstrap, Holm-corrected within the family; n.s.: $p_\text{Holm}\ge 0.05$.}
\label{tab:read}
\begin{tabular}{lrrr}
\toprule
System & FLEURS & Unscripted & Change [95\% CI] \\
\midrule
SeamlessM4T-v2 & 43.6 & 24.6 & -18.9 [-23.0, -14.7] \\
BuzzASR-large-v3 & 37.2 & 26.5 & -10.7 [-14.5, -6.6] \\
pashto-asr-v3 & 34.9 & 30.2 & -4.7 [-7.6, -1.7] \\
w2v-b2-aug & 34.6 & 30.8 & -3.7 [-6.8, -0.7] (n.s.) \\
MMS-1B & 43.4 & 42.2 & -1.2 [-4.5, 2.0] (n.s.) \\
Adnan-small-s2 & 39.7 & 44.2 & +4.5 [0.5, 8.7] (n.s.) \\
xls-r-300m-ps & 50.5 & 61.8 & +11.3 [7.6, 14.8] \\
ps\_base\_l1 & 64.0 & 57.2 & -6.8 [-16.1, 0.7] (n.s.) \\
pashto-asr-base & 60.9 & 67.0 & +6.1 [1.4, 10.3] \\
Whisper large-v3 & 89.5 & 81.0 & -8.5 [-10.4, -6.6] \\
\bottomrule
\end{tabular}
\end{table}

%% file: tables/model_pairs.tex
\begin{table}[tbp]
\centering
\small

\caption{Paired differences in WER (first system minus second) on the same clips, speaker-cluster bootstrap, Holm-corrected; n.s.: $p_\text{Holm}\ge 0.05$.}
\label{tab:pairs}
\begin{tabular}{llr}
\toprule
Comparison & Test set & Difference [95\% CI] \\
\midrule
SeamlessM4T-v2 $-$ pashto-asr-v3 & FLEURS & +8.7 [7.0, 10.4] \\
SeamlessM4T-v2 $-$ pashto-asr-v3 & Southern & -3.9 [-7.1, -0.3] (n.s.) \\
SeamlessM4T-v2 $-$ pashto-asr-v3 & Northern & -5.4 [-7.8, -2.9] \\
SeamlessM4T-v2 $-$ pashto-asr-v3 & Central & -7.3 [-9.1, -5.6] \\
SeamlessM4T-v2 $-$ pashto-asr-v3 & pooled & -5.5 [-7.2, -3.6] \\
SeamlessM4T-v2 $-$ w2v-b2-aug & FLEURS & +9.0 [7.5, 10.7] \\
SeamlessM4T-v2 $-$ w2v-b2-aug & Southern & -5.0 [-8.7, -0.5] (n.s.) \\
SeamlessM4T-v2 $-$ w2v-b2-aug & Northern & -6.0 [-8.7, -3.1] \\
SeamlessM4T-v2 $-$ w2v-b2-aug & Central & -7.6 [-9.8, -5.3] \\
SeamlessM4T-v2 $-$ w2v-b2-aug & pooled & -6.2 [-8.0, -4.0] \\
pashto-asr-v3 $-$ w2v-b2-aug & FLEURS & +0.3 [-0.4, 1.0] (n.s.) \\
pashto-asr-v3 $-$ w2v-b2-aug & Southern & -1.0 [-1.9, -0.2] (n.s.) \\
pashto-asr-v3 $-$ w2v-b2-aug & Northern & -0.6 [-1.4, 0.1] (n.s.) \\
pashto-asr-v3 $-$ w2v-b2-aug & Central & -0.3 [-0.9, 0.3] (n.s.) \\
pashto-asr-v3 $-$ w2v-b2-aug & pooled & -0.7 [-1.1, -0.2] \\
pashto-asr-v3 $-$ xls-r-300m-ps & FLEURS & -15.6 [-16.7, -14.6] \\
pashto-asr-v3 $-$ xls-r-300m-ps & Southern & -28.5 [-30.2, -27.0] \\
pashto-asr-v3 $-$ xls-r-300m-ps & Northern & -29.5 [-32.8, -25.7] \\
pashto-asr-v3 $-$ xls-r-300m-ps & Central & -36.5 [-39.0, -33.6] \\
pashto-asr-v3 $-$ xls-r-300m-ps & pooled & -31.6 [-33.8, -29.6] \\
MMS-1B $-$ xls-r-300m-ps & FLEURS & -7.1 [-8.1, -6.1] \\
MMS-1B $-$ xls-r-300m-ps & Southern & -17.1 [-17.9, -16.0] \\
MMS-1B $-$ xls-r-300m-ps & Northern & -18.7 [-20.5, -16.5] \\
MMS-1B $-$ xls-r-300m-ps & Central & -23.0 [-25.5, -20.3] \\
MMS-1B $-$ xls-r-300m-ps & pooled & -19.6 [-21.1, -18.1] \\
SeamlessM4T-v2 $-$ BuzzASR-large-v3 & FLEURS & +6.4 [4.7, 8.1] \\
SeamlessM4T-v2 $-$ BuzzASR-large-v3 & Southern & -0.2 [-3.8, 4.1] (n.s.) \\
SeamlessM4T-v2 $-$ BuzzASR-large-v3 & Northern & -3.1 [-7.1, 0.7] (n.s.) \\
SeamlessM4T-v2 $-$ BuzzASR-large-v3 & Central & -2.4 [-3.3, -1.5] \\
SeamlessM4T-v2 $-$ BuzzASR-large-v3 & pooled & -1.8 [-3.8, 0.3] (n.s.) \\
BuzzASR-large-v3 $-$ pashto-asr-v3 & FLEURS & +2.3 [1.3, 3.4] \\
BuzzASR-large-v3 $-$ pashto-asr-v3 & Southern & -3.7 [-5.2, -2.6] \\
BuzzASR-large-v3 $-$ pashto-asr-v3 & Northern & -2.3 [-5.6, 2.6] (n.s.) \\
BuzzASR-large-v3 $-$ pashto-asr-v3 & Central & -4.9 [-6.2, -3.5] \\
BuzzASR-large-v3 $-$ pashto-asr-v3 & pooled & -3.7 [-5.1, -1.9] \\
\bottomrule
\end{tabular}
\end{table}

%% file: tables/test_split.tex
\begin{table}[tbp]
\centering
\small

\caption{All systems on the same held-out Omnilingual test-split clips (6 speakers, flagged clips removed), the only subset on which OmniASR can be compared with the others.}
\label{tab:testsplit}
\begin{tabular}{lrrr}
\toprule
System & Clips & WER & CER \\
\midrule
SeamlessM4T-v2 & 240 & 27.9 & 14.2 \\
BuzzASR-large-v3 & 240 & 28.5 & 11.6 \\
pashto-asr-v3 & 240 & 29.7 & 10.4 \\
w2v-b2-aug & 240 & 29.8 & 10.4 \\
MMS-1B & 240 & 41.4 & 14.5 \\
OmniASR-CTC$^\dagger$ & 240 & 34.0 & 11.2 \\
Adnan-small-s2 & 240 & 44.0 & 28.7 \\
xls-r-300m-ps & 240 & 59.0 & 22.3 \\
ps\_base\_l1 & 240 & 57.1 & 32.5 \\
pashto-asr-base & 240 & 64.9 & 28.3 \\
Whisper large-v3 & 240 & 82.7 & 32.9 \\
\bottomrule
\end{tabular}
\par\smallskip\parbox{0.95\linewidth}{\footnotesize $^\dagger$Trained on the Omnilingual training split.}
\end{table}

%% file: tables/annotation.tex
\begin{table}[tbp]
\centering
\footnotesize
\setlength{\tabcolsep}{4pt}
\caption{Blind native-speaker judgement of yeh-only substitutions (\%, 95\% interval resampling clips). Real error: the reference spelling matches the audio. Reference differs: the system spelling matches the audio. Non-standard: the reference spelling of the word is wrong or non-standard. Items judged neither or unclear are excluded. A system row counts every item on which that system made the substitution. Non-standard is over all 75 labelled items per test set.}
\label{tab:annotation}
\begin{tabular}{lrrrrr}
\toprule
Group & Items & Real error & Reference differs & Free variation & Non-standard \\
\midrule
All items & 279 & 62.0 {\footnotesize [56.1, 67.9]} & 34.4 {\footnotesize [28.6, 40.4]} & 3.6 {\footnotesize [1.8, 5.9]} & 23.3 {\footnotesize [18.4, 28.4]} \\
FLEURS & 63 & 54.0 {\footnotesize [40.9, 65.7]} & 44.4 {\footnotesize [31.7, 58.5]} & 1.6 {\footnotesize [0.0, 4.8]} & 18.7 {\footnotesize [9.5, 28.9]} \\
Southern & 72 & 51.4 {\footnotesize [39.0, 64.3]} & 47.2 {\footnotesize [34.3, 59.7]} & 1.4 {\footnotesize [0.0, 4.4]} & 38.7 {\footnotesize [27.0, 50.0]} \\
Northern & 69 & 60.9 {\footnotesize [49.2, 72.6]} & 33.3 {\footnotesize [22.1, 45.1]} & 5.8 {\footnotesize [1.4, 11.6]} & 30.7 {\footnotesize [20.0, 42.4]} \\
Central & 75 & 80.0 {\footnotesize [70.8, 88.9]} & 14.7 {\footnotesize [6.9, 22.7]} & 5.3 {\footnotesize [1.3, 11.2]} & 5.3 {\footnotesize [1.3, 11.0]} \\
\midrule
Word-final & 188 & 65.4 {\footnotesize [58.3, 72.8]} & 34.0 {\footnotesize [26.7, 41.2]} & 0.5 {\footnotesize [0.0, 1.6]} & -- \\
Word-internal & 91 & 54.9 {\footnotesize [44.4, 65.2]} & 35.2 {\footnotesize [25.0, 45.6]} & 9.9 {\footnotesize [4.3, 16.7]} & -- \\
\midrule
SeamlessM4T-v2 & 102 & 37.3 {\footnotesize [28.3, 47.1]} & 57.8 {\footnotesize [48.0, 67.3]} & 4.9 {\footnotesize [1.0, 9.6]} & -- \\
pashto-asr-v3 & 130 & 64.6 {\footnotesize [56.1, 72.9]} & 31.5 {\footnotesize [23.2, 40.0]} & 3.8 {\footnotesize [0.8, 7.1]} & -- \\
w2v-b2-aug & 126 & 61.1 {\footnotesize [52.4, 69.8]} & 33.3 {\footnotesize [25.0, 41.9]} & 5.6 {\footnotesize [1.6, 9.8]} & -- \\
MMS-1B & 118 & 76.3 {\footnotesize [67.8, 83.5]} & 20.3 {\footnotesize [13.3, 27.9]} & 3.4 {\footnotesize [0.8, 6.9]} & -- \\
\bottomrule
\end{tabular}
\end{table}

%% file: tables/final_yeh.tex
\begin{table}[tbp]
\centering
\small

\caption{Distribution of word-final yeh letters (\%) in references and system outputs.}
\label{tab:finalyeh}
\begin{tabular}{lrrrrr}
\toprule
Source & \ps{ي} & \ps{ی} & \ps{ې} & \ps{ۍ} & \ps{ئ} \\
\midrule
FLEURS references & 37.8 & 11.7 & 44.7 & 3.8 & 2.1 \\
Southern references & 37.7 & 28.5 & 29.3 & 3.2 & 1.3 \\
Northern references & 38.6 & 15.3 & 40.7 & 4.1 & 1.3 \\
Central references & 42.0 & 12.1 & 39.9 & 4.4 & 1.5 \\
\midrule
pashto-asr-v3, FLEURS & 37.5 & 15.6 & 42.6 & 3.0 & 1.3 \\
pashto-asr-v3, Southern & 35.9 & 19.2 & 39.9 & 4.3 & 0.7 \\
SeamlessM4T-v2, FLEURS & 39.2 & 11.6 & 45.1 & 2.6 & 1.4 \\
SeamlessM4T-v2, Southern & 39.6 & 12.2 & 43.2 & 3.8 & 1.2 \\
Whisper large-v3, FLEURS & 0.0 & 100.0 & 0.0 & 0.0 & 0.0 \\
Whisper large-v3, Southern & 0.0 & 100.0 & 0.0 & 0.0 & 0.0 \\
\bottomrule
\end{tabular}
\end{table}

%% file: tables/varieties.tex
\begin{table}[tbp]
\centering
\small

\caption{WER difference between varieties at basic and yeh-folded normalisation. S: Southern, N: Northern, C: Central. $^*$: $p_\text{Holm}<0.05$ (independent speaker bootstrap).}
\label{tab:varieties}
\begin{tabular}{lrrrrrr}
\toprule
System & S$-$C basic & S$-$C yeh & S$-$N basic & S$-$N yeh & N$-$C basic & N$-$C yeh \\
\midrule
SeamlessM4T-v2 & +11.6$^*$ & +7.4 & +8.5 & +4.8 & +3.0 & +2.7 \\
BuzzASR-large-v3 & +9.4$^*$ & +5.7 & +5.6 & +2.0 & +3.8 & +3.7 \\
pashto-asr-v3 & +8.2$^*$ & +5.5 & +7.1 & +4.5 & +1.1 & +1.1 \\
w2v-b2-aug & +8.9$^*$ & +6.7$^*$ & +7.5 & +5.8 & +1.4 & +0.9 \\
MMS-1B & +6.1 & +4.5 & +7.7 & +6.2 & -1.6 & -1.7 \\
\bottomrule
\end{tabular}
\end{table}

%% file: tables/script_language.tex
\begin{table}[tbp]
\centering
\small

\caption{Script and language of the output, range over the four test sets, flagged clips removed (as for WER). SFR: script fidelity rate. Pashto-letter recall: share of utterances whose reference contains a Pashto-specific letter where the output also contains one. Urdu letters: share of outputs containing letters used in Urdu but not in Pashto.}
\label{tab:script}
\begin{tabular}{lrrr}
\toprule
System & SFR (\%) & Pashto-letter recall (\%) & Urdu letters (\%) \\
\midrule
SeamlessM4T-v2 & 100.0 & 100.0 & 0.0--0.2 \\
BuzzASR-large-v3 & 99.9--100.0 & 99.8--100.0 & 0.0 \\
pashto-asr-v3 & 100.0 & 99.4--100.0 & 0.0 \\
w2v-b2-aug & 100.0 & 99.8--100.0 & 0.0 \\
MMS-1B & 99.6--99.9 & 99.8--100.0 & 0.0 \\
OmniASR-CTC$^\dagger$ & 99.8--100.0 & 99.2--100.0 & 0.0--0.4 \\
Adnan-small-s2 & 99.9--100.0 & 99.6--100.0 & 0.0--0.3 \\
xls-r-300m-ps & 100.0 & 99.5--100.0 & 0.0 \\
ps\_base\_l1 & 100.0 & 99.5--100.0 & 0.0 \\
pashto-asr-base & 100.0 & 99.4--100.0 & 0.0--0.8 \\
Whisper large-v3 & 100.0 & 0.4--4.8 & 21.2--41.0 \\
\bottomrule
\end{tabular}
\end{table}

%% file: tables/repetition.tex
\begin{table}[tbp]
\centering
\small

\caption{Runaway decoding. Loops: utterances whose output is more than twice the reference length plus 10 words (all test sets, all clips). Capping: WER reduction when any word repeated more than three times in a row is cut to three (range over test sets, clean subset).}
\label{tab:repeat}
\begin{tabular}{lrr}
\toprule
System & Loops & Capping effect (points) \\
\midrule
SeamlessM4T-v2 & 3 & 0.0 \\
BuzzASR-large-v3 & 3 & 0.0--0.1 \\
pashto-asr-v3 & 0 & 0.0 \\
w2v-b2-aug & 0 & 0.0 \\
MMS-1B & 0 & 0.0 \\
OmniASR-CTC$^\dagger$ & 0 & 0.0 \\
Adnan-small-s2 & 4 & 0.0--0.3 \\
xls-r-300m-ps & 0 & 0.0 \\
ps\_base\_l1 & 16 & 2.2--3.8 \\
pashto-asr-base & 12 & 1.7--2.1 \\
Whisper large-v3 & 4 & 0.0--0.3 \\
\bottomrule
\end{tabular}
\end{table}

%% file: sections/08_discussion.tex
\section{Discussion and recommendations}
\label{sec:discussion}

Each of the five error sources suggests a different fix. None of the recommendations below needs a new model.

\paragraph{Evaluate on the speech the system will meet.}
FLEURS ranks systems in a different order from unscripted speech (Section~\ref{sec:res-read}). The two systems that lead on FLEURS were fine-tuned on FLEURS data. The two that lead on unscripted speech are SeamlessM4T, which does not document whether it used FLEURS, and \texttt{BuzzASR-large-v3}, which was fine-tuned on FLEURS and Common Voice, both read speech, and still does well on unscripted speech. These are observations about released systems; the study does not isolate the effect of any training choice. Pashto results reported only on FLEURS or Common Voice describe performance on read sentences and should be labelled that way. Anyone choosing a system for interviews, broadcasts or voice interfaces should test on unscripted speech, and the Omnilingual Pashto data, with the flagged utterances removed, is one public option.

\paragraph{Treat the yeh letters as both a recognition problem and a data problem.}
Between 18 and 33\% of the best systems' word substitutions are yeh-only. About three in five of these are real errors on endings that mark gender, number, case and person, and about one in three lie in the reference spellings (Section~\ref{sec:res-ortho}). On the system side, these endings deserve targeted attention in training data and error analysis, because getting them wrong changes meaning. On the data side, training transcripts should be checked against one documented spelling convention, so that a system learns a single rule rather than a mixture of its transcribers' habits. Test references should be checked for non-standard yeh spellings, which were common in the Southern data, and corpus releases should document their convention. Evaluations can report the yeh-folded WER next to the standard figure, as an upper bound on the error that lies in yeh spelling rather than as a corrected WER.

\paragraph{Check the output language as well as the script.}
Script fidelity separated systems that write Arabic script from those that do not, which was the failure it was designed to catch \citep{Rahman2026SFR}. It did not catch Whisper large-v3 producing Persian- and Urdu-style spelling (Section~\ref{sec:res-script}). For Pashto, a check on Pashto-specific letters takes one line of code and catches this case. For other languages that share a script with a better-resourced neighbour, a text language identifier would play the same role. Script fidelity and a language check measure different things and should be reported together.

\paragraph{Use many speakers, and report intervals over speakers.}
Per-speaker WER varies more within varieties than between them (Section~\ref{sec:res-speakers}). The official Omnilingual test splits have two speakers per variety; a comparison of varieties on them would mostly compare four individuals. Evaluations that want to say anything about varieties need tens of speakers per variety and confidence intervals that resample speakers, not utterances. Utterance-level intervals understate the uncertainty because clips from one speaker are correlated.

\paragraph{Report runaway outputs separately.}
A single runaway utterance moved one system's FLEURS WER by 3.2 points, and which utterances run away depends on numerical details of decoding (Section~\ref{sec:res-repeat}). Sequence-to-sequence systems should be run with a cap on output length. Evaluations should report the number of runaway outputs and a repeat-capped WER alongside the standard figure, so that readers can see whether a difference between systems comes from a handful of failures.

\paragraph{Check references against audio before evaluating.}
Forty-six utterances in our sample have references that no out-of-domain system comes close to, 37 of them from one Southern speaker, and the author's audit classified none of these references as matching its audio (Section~\ref{sec:mismatch}). Left in, they raise Southern WER by about four points for the strongest systems. A consensus check over several independent systems is cheap and catches these cases; we release the flagged list so that others can exclude the same utterances.

Read references need the same check. FLEURS references are the sentences the speakers were asked to read, not transcripts of what they said, so a misreading, a repeated word or a self-correction counts against any system that transcribes the speech faithfully. Our data suggest this matters. Taking the best system on each clip, the median WER is 26.7\% on FLEURS (25.0\% without references that contain numerals) but 14.6\% on both unscripted Northern and Central speech, although read sentences would be expected to be easier. Two of the three flagged FLEURS clips are readings of the same sentence, which contains the Latin-script word \textit{luna}, and in both the speaker said the words in a different order from the prompt. Hard vocabulary in the Wikimedia-derived sentences explains part of the gap; reading errors that the references do not record are a likely second cause. A manual audit of randomly sampled FLEURS clips would settle how large it is, and we leave it to future work.

\paragraph{Document training data in model cards.}
Two of the five fine-tuned models we released had model cards that did not name their training data. We had to piece it together from training logs and our own records (Section~\ref{sec:systems}). The missing information led our earlier preprint to an unsupported conclusion about data augmentation. A model card that names its training and evaluation data would have prevented that.

%% file: sections/09_limitations.tex
\section{Limitations}
\label{sec:limitations}

\paragraph{Kind of speech.} The unscripted material is prompted monologue: one speaker answering a question, recorded for a corpus. It contains hesitations and repairs but no turn-taking, overlap, telephone channels or broadcast conditions, so our figures do not describe conversational or broadcast Pashto.

\paragraph{Read against unscripted.} FLEURS and the Omnilingual sample differ in content, recording conditions and transcription conventions as well as speaking style. Our comparison of the two describes how FLEURS results transfer, not the effect of spontaneity alone.

\paragraph{Speakers and varieties.} The sample has about ten speakers per variety. Variety labels are taken from the release, which does not say where speakers come from, and one speaker identifier appears in all three varieties without any indication of whether it is one person. Claims about varieties are correspondingly narrow (Section~\ref{sec:res-speakers}).

\paragraph{Orthography.} Yeh folding gives only an upper bound on spelling-related error. The native-speaker audit measures the split on 300 items judged by one annotator, the author, working blind to which spelling was the reference; self-agreement on repeated items was 16 of 20 ($\kappa = 0.64$). The items were drawn from substitutions the systems made, so the proportions describe those substitutions rather than every yeh letter in the data. A second annotator and references corrected to one convention would strengthen the result.

\paragraph{Transcript mismatches.} The 50\% threshold for flagging mismatches was set after we inspected the worst speaker. Results move by at most 0.6 points between thresholds of 40 and 60\%, but other mismatches below the threshold may remain. The audit of the flagged clips was done by one listener, the author; Table~\ref{tab:policies} shows which results depend on excluding them.

\paragraph{Systems.} The fine-tuned systems differ in architecture, training data and training length at once, so we make no claims about the effect of any single training choice. The training data of three of them (\texttt{pashto-asr-v3}, \texttt{ps\_base\_l1} and \texttt{Adnan-small-s2}) are known only from training logs and, for the author's models, the author's records. For the third-party models we rely on their model cards, which do not mention the Omnilingual corpus. SeamlessM4T does not document its Pashto training data, and MMS documents it only at corpus level; both were released about two years before the Omnilingual corpus, so we assume they were not trained on it.

\paragraph{Output language.} The Pashto-letter and Urdu-letter measures are letter-inventory heuristics. They show that Whisper large-v3 does not write Pashto orthography; they do not identify which language it writes.

\paragraph{Numerals.} The normaliser deletes digits, so spoken numbers written as numerals in 86 references cannot be scored. They raise SeamlessM4T's FLEURS WER more than that of the CTC systems; Table~\ref{tab:policies} gives the main comparisons without them.

\paragraph{Read references.} FLEURS references record the prompt sentences, not what each speaker said. We did not audit them, so FLEURS WER includes an unknown share of reading errors that no system could avoid (Section~\ref{sec:discussion}).

\paragraph{Numerical details.} All inference ran in float32 on Apple hardware. Runaway decoding in the Whisper fine-tunes depends on such details, so their WER may differ by a few points on other hardware, as the comparison with our earlier preprint shows.

%% file: sections/10_conclusion.tex
\section{Conclusion}
\label{sec:conclusion}

We evaluated eleven ASR systems on read Pashto and on 9.3~hours of unscripted Pashto from 31 speakers, which none of them apart from OmniASR saw in training, and divided their errors by source. These results exclude 46 clips whose transcripts the author's audit found not to record the speech; the main ranking results also hold with them kept (Table~\ref{tab:policies}). Read-speech results did not predict unscripted results: the system best on unscripted speech was 8.7 to 9.0 points behind the best on FLEURS. For the four strongest systems, the apparent difference between Southern and Central Pashto fell from 8.2--11.6 to 5.5--7.4 points once yeh spelling was folded, and variety explained at most about a quarter of the variance in per-speaker WER. Between 18 and 33\% of the strongest systems' word substitutions concerned only the yeh letters. A blind, author-led native-speaker audit found about three in five of these to be real errors on grammatical endings and one in three to lie in the references. Script fidelity did not detect Whisper's Persian- and Urdu-style spelling, and a few runaway outputs moved one system's WER by several points.

In practice this means: test on unscripted speech, give Pashto's grammatical endings more attention, standardise and check yeh spelling in training and test data, check output language as well as script, use many speakers with speaker-level intervals, report runaway outputs, and check references against audio. We release all hypotheses, the annotations, the scoring code and the list of flagged utterances so that later Pashto results can be compared directly with these.

%% file: sections/backmatter.tex
\section*{Data availability}
The evaluation data are public: FLEURS (\texttt{google/fleurs}, configuration \texttt{ps\_af}, CC-BY-4.0) and the Omnilingual ASR Corpus (\texttt{facebook/omnilingual-asr-corpus}, configurations \texttt{pbt\_Arab}, \texttt{pbu\_Arab} and \texttt{pst\_Arab}, CC-BY-4.0). The per-utterance hypotheses of all eleven systems, the list of sampled clips, the list of flagged transcript mismatches, the native-speaker annotation labels with clip identifiers, all result tables and the inference, scoring, statistics and figure code are released at \url{https://huggingface.co/datasets/ihanif/pashto-asr-error-sources}.

\section*{Declaration of competing interest}
The author trained and publicly released five of the eleven evaluated systems (\texttt{pashto-asr-v3}, \texttt{w2v-b2-aug}, \texttt{xls-r-300m-ps}, \texttt{pashto-asr-base} and \texttt{ps\_base\_l1}). They are evaluated as released, with no further training, and the same inference, normalisation and scoring apply to every system. The author also contributed to the Mozilla Common Voice Pashto corpus, on which two of these models were partly trained; Common Voice is not used as a test set here. The author has no financial interests or other relationships that could have influenced the work reported in this paper.

\section*{Declaration of generative AI and AI-assisted technologies in the manuscript preparation process}
During the preparation of this work the author used Claude Code (Anthropic) to help write analysis scripts, check reported figures against the result files, and edit prose. After using this tool, the author reviewed and edited the content as needed and takes full responsibility for the content of the published article.

\section*{Ethics}
No participants were recruited and no new recordings were made. The study uses only public speech corpora released under CC-BY-4.0 and the outputs of publicly released models. The annotation was carried out by the author on these public recordings.

\section*{Funding}
This research did not receive any specific grant from funding agencies in the public, commercial, or not-for-profit sectors.

\section*{CRediT authorship contribution statement}
\textbf{Hanif Rahman:} Conceptualization, Methodology, Software, Formal analysis, Investigation, Data curation, Visualization, Writing -- original draft, Writing -- review \& editing.

%% file: sections/appendix.tex
\appendix

\section{Transcript mismatches: thresholds and all-clip results}
\label{app:sensitivity}

Table~\ref{tab:sensitivity} repeats the clean basic-level WER of every system under mismatch thresholds of 40, 50 and 60\% CER. No figure moves by more than 0.6 points. The flagged utterances at each threshold are released with the results.

\input{tables/app_sensitivity}

Table~\ref{tab:allclips} gives the main results with every clip kept, and Table~\ref{tab:policies} the main comparisons under three exclusion policies (Section~\ref{sec:mismatch}).

\input{tables/app_all_clips}

\input{tables/app_policies}

\section{Orthographic error by system}
\label{app:ortho}

Table~\ref{tab:ortho} gives, for every system, the range over the four test sets of three measures summarised in Figure~\ref{fig:ortho}: the WER change from folding non-Pashto look-alike code points, the WER reduction from merging the yeh letters, and the share of word substitutions that differ from the reference only in a yeh letter.

\input{tables/orthography}

\section{Speaker results}
\label{app:speakers}

Table~\ref{tab:speakers} summarises speaker variation for every system, and Table~\ref{tab:perspeaker} gives clean basic-level WER for every Omnilingual speaker in the sample.

\input{tables/speakers}

Speaker identifiers are those of the release and are numbered within each variety. Southern \texttt{spk21} has 3 clean clips because 37 of its 40 sampled clips are flagged (Section~\ref{sec:mismatch}).

\input{tables/app_speakers}

\section{Reproduction of the earlier preprint}
\label{app:reproduction}

Table~\ref{tab:reproduction} compares FLEURS WER in this study with the figures in our earlier preprint \citep{Rahman2026Benchmark}. The preprint ran on a CUDA GPU at half precision with its own normaliser and its own chunking; this study runs every system in float32 on Apple hardware with the normaliser of Section~\ref{sec:norm}. Rescoring this study's hypotheses with the preprint's normaliser gives 35.4\% for \texttt{pashto-asr-v3}, 35.1\% for \texttt{w2v-b2-aug} and 43.9\% for MMS-1B, matching the preprint's 35.4, 35.1 and 43.8, so the small differences in the table come from normalisation. The one large difference, \texttt{ps\_base\_l1}, comes from runaway decoding (Section~\ref{sec:res-repeat}).

\input{tables/app_reproduction}

\section{Normaliser specification}
\label{app:normaliser}

The normaliser is applied identically to references and hypotheses. Steps for the basic level, in order:
\begin{enumerate}
\item Unicode NFC normalisation.
\item Replace every bracketed tag \texttt{<...>} with a space. This removes \texttt{<hesitation>}, \texttt{<noise>}, \texttt{<laugh>} and \texttt{<unintelligible>} together with their misspelt and space-padded variants in the release.
\item Delete zero-width non-joiner (U+200C) and zero-width joiner (U+200D).
\item Delete Arabic diacritics U+064B to U+065F, superscript alef U+0670 and tatweel U+0640.
\item Replace ASCII, Arabic-Indic and extended Arabic-Indic digits with a space.
\item Replace every character in the Unicode categories punctuation, symbol, separator and other (P, S, Z, C) with a space.
\item Lowercase Latin letters and collapse runs of whitespace to one space.
\end{enumerate}
The variants level then maps \ps{ك}$\to$\ps{ک}, \ps{ى}$\to$\ps{ی}, \ps{ة}$\to$\ps{ه}, \ps{ۀ}$\to$\ps{ه}, \ps{ہ}$\to$\ps{ه}, \ps{ھ}$\to$\ps{ه}, \ps{گ}$\to$\ps{ګ}, \ps{أ}$\to$\ps{ا}, \ps{إ}$\to$\ps{ا}, \ps{ٱ}$\to$\ps{ا}, \ps{ؤ}$\to$\ps{و} and \ps{ٸ}$\to$\ps{ئ}. The yeh level further maps \ps{ي}, \ps{ې}, \ps{ۍ} and \ps{ئ} to \ps{ی}. The implementation, with unit tests, is released as \texttt{06\_score\_omnilingual.py}.

%% file: tables/app_sensitivity.tex
\begin{table}[tbp]
\centering
\scriptsize
\setlength{\tabcolsep}{4pt}
\caption{Clean basic WER under three mismatch thresholds (flagged utterances: 53 at 40\%, 46 at 50\%, 40 at 60\%).}
\label{tab:sensitivity}
\begin{tabular}{lrrrrrrrrrrrr}
\toprule
System & FLE. 40 & FLE. 50 & FLE. 60 & Sou. 40 & Sou. 50 & Sou. 60 & Nor. 40 & Nor. 50 & Nor. 60 & Cen. 40 & Cen. 50 & Cen. 60 \\
\midrule
SeamlessM4T-v2 & 43.4 & 43.6 & 43.7 & 31.2 & 31.3 & 31.7 & 22.8 & 22.8 & 22.8 & 19.5 & 19.7 & 19.7 \\
BuzzASR-large-v3 & 37.1 & 37.2 & 37.2 & 31.4 & 31.5 & 31.9 & 25.8 & 25.8 & 25.8 & 21.9 & 22.1 & 22.1 \\
pashto-asr-v3 & 34.7 & 34.9 & 34.9 & 35.1 & 35.2 & 35.6 & 28.1 & 28.1 & 28.1 & 26.8 & 27.0 & 27.0 \\
w2v-b2-aug & 34.4 & 34.6 & 34.6 & 36.1 & 36.2 & 36.7 & 28.7 & 28.7 & 28.7 & 27.1 & 27.3 & 27.3 \\
MMS-1B & 43.3 & 43.4 & 43.4 & 46.5 & 46.6 & 47.0 & 38.9 & 38.9 & 38.9 & 40.4 & 40.5 & 40.5 \\
Adnan-small-s2 & 39.6 & 39.7 & 39.8 & 50.1 & 50.2 & 50.5 & 42.4 & 42.4 & 42.4 & 39.8 & 39.9 & 39.9 \\
xls-r-300m-ps & 50.4 & 50.5 & 50.6 & 63.6 & 63.7 & 63.9 & 57.6 & 57.6 & 57.6 & 63.5 & 63.5 & 63.5 \\
ps\_base\_l1 & 63.9 & 64.0 & 64.2 & 62.4 & 62.4 & 63.0 & 55.2 & 55.2 & 55.2 & 53.6 & 53.7 & 53.7 \\
pashto-asr-base & 60.8 & 60.9 & 61.0 & 68.6 & 68.6 & 68.8 & 62.8 & 62.8 & 62.8 & 69.0 & 69.0 & 69.0 \\
Whisper large-v3 & 89.5 & 89.5 & 89.6 & 81.1 & 81.1 & 81.3 & 81.4 & 81.4 & 81.4 & 80.4 & 80.5 & 80.5 \\
\bottomrule
\end{tabular}
\end{table}

%% file: tables/app_all_clips.tex
\begin{table}[tbp]
\centering
\footnotesize
\setlength{\tabcolsep}{4pt}
\caption{WER with 95\% bootstrap interval, and CER (\%), basic normalisation, with every clip kept (no mismatch filtering). Compare Table~\ref{tab:main}.}
\label{tab:allclips}
\begin{tabular}{lcccc}
\toprule
System & FLEURS & Southern & Northern & Central \\
\midrule
SeamlessM4T-v2 & 43.8 [41.7, 46.1] / 21.3 & 35.7 [27.8, 47.4] / 17.3 & 23.1 [16.9, 31.0] / 10.0 & 19.9 [16.3, 23.8] / 8.4 \\
BuzzASR-large-v3 & 37.3 [35.6, 39.0] / 15.0 & 35.9 [28.4, 48.3] / 14.9 & 26.1 [19.1, 35.1] / 9.8 & 22.3 [19.4, 25.7] / 7.9 \\
pashto-asr-v3 & 35.0 [33.6, 36.5] / 13.3 & 39.3 [32.5, 50.6] / 15.9 & 28.4 [24.2, 33.5] / 9.2 & 27.2 [24.5, 29.9] / 9.2 \\
w2v-b2-aug & 34.7 [33.2, 36.2] / 13.3 & 40.4 [33.3, 51.9] / 16.1 & 29.0 [24.9, 33.6] / 9.3 & 27.5 [25.0, 30.1] / 9.2 \\
MMS-1B & 43.5 [42.0, 45.0] / 16.1 & 50.0 [43.9, 60.1] / 19.7 & 39.2 [33.6, 45.4] / 13.2 & 40.7 [36.8, 44.5] / 13.7 \\
OmniASR-CTC$^\dagger$ & 47.9 [46.4, 49.4] / 18.0 & 37.2 [34.5, 40.7] / 13.0 & 36.4 [25.0, 45.0] / 11.4 & 25.9 [24.9, 26.9] / 8.1 \\
Adnan-small-s2 & 39.9 [38.1, 41.9] / 17.8 & 53.5 [47.2, 62.4] / 35.5 & 42.6 [34.7, 51.0] / 26.3 & 40.0 [35.8, 44.2] / 25.6 \\
xls-r-300m-ps & 50.6 [49.1, 52.2] / 19.6 & 66.0 [61.0, 73.1] / 27.8 & 57.8 [50.4, 65.7] / 21.9 & 63.6 [59.0, 67.6] / 24.6 \\
ps\_base\_l1 & 64.2 [59.5, 72.4] / 32.8 & 65.5 [58.1, 75.1] / 38.2 & 55.4 [45.5, 65.2] / 30.8 & 53.8 [45.7, 62.1] / 30.7 \\
pashto-asr-base & 61.0 [58.1, 64.5] / 28.4 & 70.7 [65.6, 77.3] / 33.0 & 62.9 [56.9, 68.5] / 26.5 & 69.1 [63.7, 74.3] / 31.4 \\
Whisper large-v3 & 89.6 [88.5, 90.8] / 35.0 & 82.7 [79.4, 87.7] / 34.3 & 81.5 [78.9, 84.3] / 30.6 & 80.5 [78.1, 82.8] / 30.2 \\
\bottomrule
\end{tabular}
\end{table}

%% file: tables/app_policies.tex
\begin{table}[tbp]
\centering
\footnotesize
\setlength{\tabcolsep}{4pt}
\caption{Main comparisons (WER points) under three exclusion policies for the 46 flagged clips: all removed (headline results), only the 8 the audit classified as describing different speech removed, and none removed. The last column also removes the 86 references that contain numerals (72 FLEURS, 14 Omnilingual), which the basic normaliser cannot score. Positive values mean the first system, or the first test set, has higher WER. n.s.: not significant after Holm correction; all other differences are significant.}
\label{tab:policies}
\begin{tabular}{lrrrr}
\toprule
Comparison & 46 removed & 8 removed & none removed & 46 + numerals \\
\midrule
\multicolumn{5}{l}{\textit{System pairs (basic)}} \\
SeamlessM4T $-$ pashto-asr-v3, FLEURS & +8.7 & +8.8 & +8.8 & +6.6 \\
SeamlessM4T $-$ pashto-asr-v3, unscripted & -5.5 & -5.4 & -5.4 & -5.6 \\
SeamlessM4T $-$ w2v-b2-aug, FLEURS & +9.0 & +9.1 & +9.1 & +7.1 \\
SeamlessM4T $-$ w2v-b2-aug, unscripted & -6.2 & -6.1 & -6.0 & -6.2 \\
BuzzASR $-$ pashto-asr-v3, FLEURS & +2.3 & +2.3 & +2.3 & +1.9 \\
BuzzASR $-$ pashto-asr-v3, unscripted & -3.7 & -3.6 & -3.6 & -3.7 \\
SeamlessM4T $-$ BuzzASR, unscripted & -1.8 n.s. & -1.8 n.s. & -1.8 n.s. & -1.9 n.s. \\
\midrule
\multicolumn{5}{l}{\textit{System pairs (yeh folded)}} \\
SeamlessM4T $-$ pashto-asr-v3, unscripted & -3.1 n.s. & -3.1 n.s. & -3.0 n.s. & -3.2 \\
BuzzASR $-$ pashto-asr-v3, unscripted & -2.8 & -2.8 n.s. & -2.7 n.s. & -2.8 \\
\midrule
\multicolumn{5}{l}{\textit{FLEURS minus unscripted (basic)}} \\
SeamlessM4T-v2 & +18.9 & +17.6 & +17.2 & +16.0 \\
BuzzASR-large-v3 & +10.7 & +9.3 & +8.9 & +9.4 \\
pashto-asr-v3 & +4.7 & +3.4 n.s. & +3.0 n.s. & +3.9 n.s. \\
w2v-b2-aug & +3.7 n.s. & +2.4 n.s. & +2.1 n.s. & +2.7 n.s. \\
\midrule
\multicolumn{5}{l}{\textit{Southern minus Central (basic)}} \\
SeamlessM4T-v2 & +11.6 & +15.5 & +15.8 & +11.8 \\
BuzzASR-large-v3 & +9.4 & +13.3 & +13.6 & +9.5 \\
pashto-asr-v3 & +8.2 & +11.8 & +12.2 & +8.3 \\
w2v-b2-aug & +8.9 & +12.6 & +12.9 & +9.0 \\
\bottomrule
\end{tabular}
\end{table}

%% file: tables/orthography.tex
\begin{table}[tbp]
\centering
\small

\caption{Orthographic share of error, range over the four test sets. Variants: WER change from folding non-Pashto look-alike code points. Yeh fold: WER reduction from merging the five yeh letters. Yeh-only: share of word substitutions that differ from the reference only in yeh letters.}
\label{tab:ortho}
\begin{tabular}{lrrr}
\toprule
System & Variants (max) & Yeh fold (points) & Yeh-only subs. (\%) \\
\midrule
SeamlessM4T-v2 & 0.1 & 3.8--8.0 & 17.7--29.6 \\
BuzzASR-large-v3 & 0.0 & 5.6--9.3 & 21.5--33.2 \\
pashto-asr-v3 & 0.0 & 6.7--9.5 & 21.7--30.8 \\
w2v-b2-aug & 0.0 & 6.4--8.6 & 21.2--27.6 \\
MMS-1B & 0.0 & 6.8--8.4 & 18.1--20.3 \\
Adnan-small-s2 & 0.0 & 6.0--7.4 & 20.4--28.3 \\
xls-r-300m-ps & 0.0 & 4.4--6.6 & 7.0--13.8 \\
ps\_base\_l1 & 0.1 & 3.8--6.6 & 9.7--13.7 \\
pashto-asr-base & 0.0 & 5.9--7.1 & 8.6--12.7 \\
Whisper large-v3 & 0.7 & 6.6--9.0 & 6.0--6.9 \\
\bottomrule
\end{tabular}
\end{table}

%% file: tables/speakers.tex
\begin{table}[tbp]
\centering
\small

\caption{Speaker variation on Omnilingual (clean, basic). Range: best-to-worst speaker gap within a variety, over the three varieties. $\eta^2$: share of per-speaker WER variance explained by variety. Speakers with fewer than 20 clean clips are excluded.}
\label{tab:speakers}
\begin{tabular}{lrrrr}
\toprule
System & Speakers & SD & Within-variety range & $\eta^2$ (variety) \\
\midrule
SeamlessM4T-v2 & 29 & 10.1 & 21.8--34.4 & 0.20 \\
BuzzASR-large-v3 & 29 & 9.7 & 17.5--34.4 & 0.16 \\
pashto-asr-v3 & 29 & 7.6 & 15.2--24.0 & 0.23 \\
w2v-b2-aug & 29 & 7.7 & 16.7--24.7 & 0.26 \\
MMS-1B & 29 & 8.6 & 19.9--32.5 & 0.17 \\
Adnan-small-s2 & 29 & 10.6 & 15.4--35.8 & 0.20 \\
xls-r-300m-ps & 29 & 9.6 & 21.6--42.5 & 0.11 \\
ps\_base\_l1 & 29 & 13.5 & 30.6--41.9 & 0.10 \\
pashto-asr-base & 29 & 8.6 & 23.6--30.0 & 0.14 \\
Whisper large-v3 & 29 & 3.5 & 8.5--12.7 & 0.01 \\
\bottomrule
\end{tabular}
\end{table}

%% file: tables/app_speakers.tex
\begin{table}[tbp]
\centering
\scriptsize
\setlength{\tabcolsep}{4pt}
\caption{Per-speaker WER (\%), clean basic. Clips: clean clips scored for that speaker.}
\label{tab:perspeaker}
\begin{tabular}{llrrrrrrrrrrrr}
\toprule
Variety & Speaker & Split & Clips & Seam. & Buzz & v3 & aug & MMS & Adnan & XLS-R & l1 & base & Wh-v3 \\
\midrule
Southern & spk01 & test & 40 & 37.8 & 26.3 & 30.9 & 29.9 & 39.2 & 44.2 & 56.9 & 61.5 & 60.0 & 83.9 \\
Southern & spk02 & dev & 39 & 24.0 & 29.1 & 32.3 & 33.5 & 47.7 & 46.0 & 64.0 & 61.5 & 71.9 & 81.6 \\
Southern & spk03 & train & 5 & 40.4 & 40.4 & 44.7 & 47.0 & 57.8 & 57.6 & 72.4 & 66.7 & 68.3 & 83.7 \\
Southern & spk04 & dev & 40 & 19.5 & 20.2 & 25.2 & 25.9 & 36.0 & 38.1 & 54.5 & 46.4 & 62.4 & 77.4 \\
Southern & spk05 & train & 40 & 20.9 & 26.2 & 28.7 & 31.7 & 43.1 & 44.7 & 62.1 & 55.6 & 61.8 & 81.3 \\
Southern & spk06 & train & 39 & 42.2 & 45.7 & 47.8 & 50.6 & 59.9 & 68.0 & 76.1 & 77.0 & 83.6 & 82.4 \\
Southern & spk07 & test & 40 & 34.4 & 31.7 & 35.4 & 36.2 & 46.6 & 49.9 & 61.1 & 57.9 & 67.9 & 78.6 \\
Southern & spk08 & train & 39 & 26.1 & 31.4 & 33.3 & 35.1 & 44.3 & 54.0 & 63.5 & 71.0 & 70.0 & 78.9 \\
Southern & spk09 & train & 40 & 43.4 & 47.1 & 48.7 & 48.4 & 57.5 & 57.8 & 74.2 & 76.2 & 75.0 & 82.9 \\
Southern & spk10 & train & 40 & 25.3 & 24.5 & 33.9 & 34.4 & 45.8 & 48.5 & 61.6 & 52.1 & 69.8 & 75.4 \\
Southern & spk21 & train & 3 & 48.4 & 54.1 & 54.7 & 57.2 & 73.6 & 64.2 & 84.3 & 81.1 & 74.2 & 171.7 \\
Northern & spk01 & train & 40 & 17.7 & 21.2 & 25.9 & 26.5 & 33.0 & 37.4 & 49.2 & 48.2 & 53.2 & 81.0 \\
Northern & spk02 & test & 40 & 36.5 & 50.2 & 37.4 & 38.2 & 48.9 & 60.5 & 70.0 & 79.5 & 76.5 & 89.1 \\
Northern & spk03 & train & 40 & 16.9 & 19.0 & 23.2 & 25.4 & 36.4 & 35.2 & 58.6 & 46.1 & 59.3 & 76.4 \\
Northern & spk04 & dev & 40 & 17.9 & 17.9 & 24.6 & 24.8 & 30.2 & 29.6 & 46.4 & 48.1 & 62.5 & 78.9 \\
Northern & spk05 & train & 40 & 17.3 & 19.1 & 26.9 & 28.2 & 37.1 & 43.6 & 55.7 & 43.5 & 56.9 & 77.3 \\
Northern & spk06 & test & 40 & 14.7 & 15.8 & 21.1 & 20.1 & 28.3 & 29.0 & 41.7 & 43.5 & 50.6 & 80.6 \\
Northern & spk07 & train & 40 & 16.1 & 19.4 & 22.6 & 22.5 & 34.8 & 31.4 & 50.0 & 44.8 & 67.3 & 78.4 \\
Northern & spk08 & train & 40 & 17.1 & 22.3 & 27.0 & 27.9 & 40.1 & 48.5 & 60.9 & 65.5 & 65.2 & 85.5 \\
Northern & spk09 & dev & 38 & 19.1 & 18.2 & 23.3 & 26.3 & 34.2 & 31.0 & 52.3 & 37.6 & 54.9 & 77.8 \\
Northern & spk21 & train & 40 & 49.1 & 41.0 & 45.1 & 43.6 & 60.8 & 64.8 & 84.2 & 76.8 & 74.0 & 82.5 \\
Central & spk01 & test & 40 & 16.1 & 18.0 & 24.8 & 25.4 & 47.5 & 33.6 & 62.2 & 41.1 & 70.3 & 80.1 \\
Central & spk02 & train & 40 & 16.6 & 21.2 & 29.9 & 30.1 & 41.1 & 46.8 & 66.5 & 67.7 & 74.8 & 79.8 \\
Central & spk03 & dev & 40 & 23.1 & 23.6 & 29.4 & 29.0 & 47.9 & 46.5 & 72.2 & 67.0 & 76.8 & 84.2 \\
Central & spk04 & train & 40 & 14.2 & 16.9 & 21.1 & 21.5 & 29.6 & 32.0 & 47.3 & 32.7 & 53.5 & 74.6 \\
Central & spk05 & dev & 40 & 16.4 & 17.8 & 24.1 & 25.0 & 36.9 & 32.1 & 57.8 & 44.2 & 65.2 & 78.5 \\
Central & spk06 & train & 40 & 12.1 & 16.0 & 20.8 & 22.1 & 33.0 & 33.5 & 63.5 & 40.2 & 60.7 & 75.9 \\
Central & spk07 & train & 40 & 29.4 & 30.8 & 31.9 & 30.0 & 44.4 & 47.4 & 69.5 & 70.9 & 83.5 & 86.9 \\
Central & spk08 & train & 39 & 22.5 & 25.1 & 29.8 & 30.6 & 39.8 & 44.2 & 65.3 & 56.5 & 68.1 & 82.0 \\
Central & spk09 & test & 40 & 15.9 & 20.9 & 23.4 & 24.1 & 36.0 & 38.7 & 59.5 & 46.3 & 62.5 & 81.6 \\
Central & spk21 & train & 40 & 33.9 & 33.5 & 36.0 & 38.2 & 49.5 & 39.4 & 69.8 & 63.6 & 65.9 & 76.0 \\
\bottomrule
\end{tabular}
\end{table}

%% file: tables/app_reproduction.tex
\begin{table}[tbp]
\centering
\small

\caption{FLEURS WER in the earlier preprint and in this study (all 512 utterances, basic normalisation). The preprint used a different normaliser, GPU and precision.}
\label{tab:reproduction}
\begin{tabular}{lrrr}
\toprule
System & Preprint & This study & Difference \\
\midrule
SeamlessM4T-v2 & 44.0 & 43.8 & -0.2 \\
pashto-asr-v3 & 35.4 & 35.0 & -0.4 \\
w2v-b2-aug & 35.1 & 34.7 & -0.4 \\
MMS-1B & 43.8 & 43.5 & -0.3 \\
OmniASR-CTC$^\dagger$ & 48.0 & 47.9 & -0.1 \\
xls-r-300m-ps & 51.9 & 50.6 & -1.3 \\
ps\_base\_l1 & 59.0 & 64.2 & +5.2 \\
pashto-asr-base & 61.0 & 61.0 & -0.0 \\
Whisper large-v3 & 89.8 & 89.6 & -0.2 \\
\bottomrule
\end{tabular}
\end{table}